\documentclass[a4paper,fleqn,numbers]{cas-dc}

\usepackage[expansion=false]{microtype}
\usepackage[numbers]{natbib}

\usepackage{subcaption}
\usepackage{amssymb}
\usepackage{amsmath}
\usepackage{bbm}
\usepackage{graphicx}
\usepackage{multirow}
\usepackage{booktabs}
\usepackage{xcolor}
\usepackage{colortbl}
\usepackage{arydshln}

\usepackage{threeparttable}
\usepackage{algorithm}
\usepackage{algpseudocode}
\usepackage{float}
\usepackage{caption}

\def\tsc#1{\csdef{#1}{\textsc{\lowercase{#1}}\xspace}}
\tsc{WGM}
\tsc{QE}

\begin{document}
\let\WriteBookmarks\relax
\def\floatpagepagefraction{1}
\def\textpagefraction{.001}

\shorttitle{PRISM: Progressive Disentanglement for AD Diagnosis}

\shortauthors{X. Song et al.}

\title[mode=title]{PRISM: A Progressive Disentanglement Framework for Robust Subgraph Learning in Alzheimer's Disease Diagnosis}

\author[1]{Xuhui Song}
\credit{Conceptualization, Methodology, Software, Investigation, Formal analysis, Validation, Visualization, Writing -- original draft, Writing -- review \& editing}

\author[1]{Ziwei Qin}
\credit{Methodology, Data curation, Investigation, Validation, Writing -- review \& editing}

\author[1]{Deqing Huang}
\credit{Resources, Supervision,  Writing -- review \& editing}

\author[1]{Na Qin}[orcid=0000-0002-4351-0700]
\cormark[1]
\ead{qinna@swjtu.edu.cn}
\credit{Funding acquisition, Project administration, Supervision, Writing -- review \& editing}

\author[1]{Jun Li}[orcid=0000-0003-4566-9536]
\cormark[1]
\ead{dirk.li@outlook.com}
\credit{Funding acquisition, Project administration, Methodology, Formal analysis, Writing -- review \& editing}

\affiliation[1]{
    organization={School of Electrical Engineering, Southwest Jiaotong University},
    city={Chengdu},
    postcode={611756},
    country={China}
}

\cortext[cor1]{Corresponding author}

\begin{abstract}
Structural magnetic resonance imaging plays a pivotal role in Alzheimer's disease diagnosis, yet its automated analysis faces a critical challenge: the performance of mainstream convolutional neural networks is inherently limited by their inability to explicitly model inter-regional brain interactions, while graph neural networks, despite being able to model such interactions, often introduce significant redundancy that compromises model interpretability.
Therefore, we propose PRISM, a progressive disentanglement framework designed to distill a sparse and diagnostically relevant core subgraph from complex brain networks. By employing a cohesive coarse-to-fine optimization strategy, PRISM first establishes a reliable structural prior to constrain the search space. Guided by this initialization, the model proceeds to explicitly decouple intrinsic patterns from spurious noise via dual-path disentanglement, and ultimately fortifies the reliability of the learned structure through cross-sample robustness refinement. We conducted extensive experiments on the ADNI and OASIS datasets. In the NC/AD, NC/MCI, and MCI/AD classification tasks, the model achieved accuracies of 92.78\%, 81.19\%, and 80.28\%, respectively. Crucially, PRISM compresses the initial brain graph to only 26.88\% of its nodes and 4.74\% of its edges, achieving a substantial reduction in graph complexity. Furthermore, the identified core brain regions show reasonable agreement with known AD-related atrophy patterns. This provides a useful approach to developing more concise and trustworthy GNN-based models for medical image analysis. The source code will be made publicly available upon publication.
\end{abstract}


\ExplSyntaxOn\bool_gset_true:N \g_stm_nologo_bool\ExplSyntaxOff
\maketitle

\section{Introduction}

Alzheimer's disease (AD) is a prevalent neurodegenerative disorder with a surging prevalence driven by global population aging, and it is projected to affect 152 million people worldwide by 2050 \citep{1}. Characterized by progressive memory decline, emotional disturbances, and a loss of autonomy, AD is ultimately fatal and imposes a profound burden on patients, their families, and healthcare systems. Although there is currently no cure for AD, early and accurate diagnosis followed by intervention can effectively slow its progression \citep{wang2025time}. Therefore, there is an urgent need for precise and automated diagnostic tools to facilitate early screening and clinical intervention.

AD can be assessed from multiple modalities including neuroimaging, genomics, biomarkers, and cognitive scores. Among these, brain atrophy driven by gray matter volume loss is one of the most robust pathological hallmarks of AD~\citep{gou2024tensor} and provides a direct basis for imaging-based detection. Structural magnetic resonance imaging (sMRI), being non-invasive and capable of resolving fine anatomical detail, has become the primary modality for quantifying such atrophy. Many automated sMRI analyses have adopted 3D convolutional neural networks (CNNs)~\citep{7}. While effective at local feature extraction, CNNs treat the brain as regular Euclidean data and do not explicitly model its network topology, which limits their ability to capture long-range interactions between distant regions.

To capture the long-range dependencies crucial for AD diagnosis, Transformer-based models and graph neural networks (GNNs) have emerged as two dominant paradigms. Transformers, exemplified by the vision transformer (ViT)~\citep{kunanbayev2024training}, use self-attention to model global interactions. The quadratic complexity ($O(N^2)$) of global attention, however, is costly for high-resolution 3D volumes~\citep{li2023transforming}, and Transformers typically require large-scale pre-training to establish structural inductive biases, which is difficult in medical scenarios with limited annotations---even for efficient variants such as the Swin-Transformer~\citep{liu2021swin}.

GNNs offer a more flexible formulation for modeling brain networks~\citep{chen2024comparative}, and have been explored at two granularities in brain disease analysis: population-level graphs that treat each subject as a node and capture inter-subject similarity, and individual-level graphs that construct a subject-specific network for fine-grained representation~\citep{tong2023fmri}. To avoid the heavy pre-segmentation typically required for individual graph construction, we adopt multi-instance learning (MIL), which partitions each sMRI volume into a series of patches that serve as graph nodes. This design combines CNN-based local feature extraction with GNN-based relational modeling in a single pipeline.

The GNN message-passing mechanism, which updates each node by aggregating features from all neighbors, has difficulty separating sparse pathological signals from the dense background noise and spurious correlations in brain graphs. To address this, recent subgraph learning methods distill compact, task-relevant substructures through strategies such as information bottleneck-based compression~\citep{zheng2024brainib}, differentiable graph pooling~\cite{ying2018hierarchical}, and causal reasoning~\citep{tang2024causal}. These methods typically follow a single-stage optimization paradigm that struggles to balance constraint strength against search space complexity. Weak disentanglement constraints permit stable convergence but yield only limited separation between intrinsic and spurious components~\citep{sun2022graph,an2024causal}. Stronger constraints applied over the full combinatorial space, conversely, amplify the sensitivity to structural perturbations and lead to a non-smooth loss landscape that frequently converges to suboptimal configurations~\citep{yu2022improving}. A parallel line of work adopts GFlowNet-based generative approaches~\citep{bengio2021flow,zhang2023let}, which formulate subgraph discovery as sequential sampling proportional to a reward function and offer diverse candidate explanations. These methods, however, act as post-hoc explainers built on a pre-trained GNN rather than jointly optimizing classification and subgraph structure, which can produce an explanation--decision gap: the identified subgraphs reflect the sampler's reward rather than the classifier's own reasoning.

\begin{figure}[pos=t]
  \centering
  \includegraphics[width=\linewidth]{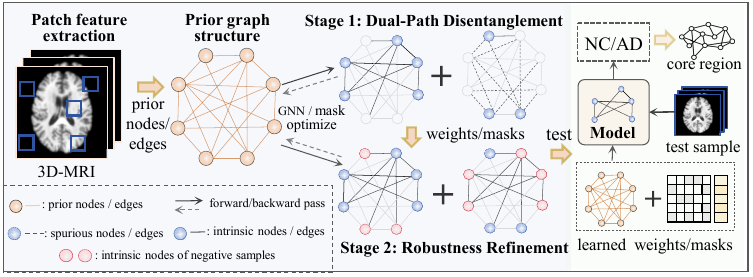}
  \caption{The PRISM framework. Unlike conventional methods that process dense and noisy brain networks, PRISM progressively distills a complex graph into a sparse subgraph. This core structure is diagnostically informative and is used as the basis for model prediction during inference.}
  \label{fig:teaser}
\end{figure}

To this end, we propose PRISM, a progressive subgraph disentanglement framework (Fig.~\ref{fig:teaser}) that resolves this dilemma by decomposing the task into stages with progressively narrowing search spaces and increasingly strong constraints. The framework first employs a contrastive probe module together with a cross-graph consistency analysis to identify high-confidence saliency nodes and candidate topological skeletons. These together form a structural prior that constrains the search space without yet imposing any disentanglement objective. Guided by this prior, a dual-path learning module then applies moderate constraints to perform an initial separation of intrinsic patterns from background noise within the reduced space. Finally, a cross-sample structural refinement mechanism imposes stronger constraints through prototype-guided fusion graphs. Because the preceding stage has already established a reasonable partition, these strong signals act on a narrow residual space rather than the full graph, allowing precise refinement without destabilizing the optimization. 

Our main contributions are three-fold:
\begin{itemize}
\item A progressive subgraph disentanglement framework that jointly optimizes for intrinsic pattern identification and spurious structure suppression, enabling the discovery of sparse yet diagnostically powerful subgraphs with improved clinical interpretability.
\item A dual-path disentanglement module that achieves a robust separation of intrinsic patterns by explicitly modeling the target subgraph while suppressing spurious connections.
\item A cross-sample structural refinement mechanism that actively refines the learned subgraph's invariance and enhances the model's robustness through structural intervention at the input level.
\end{itemize}

\section{Related Work}

\subsection{GNN in Brain Disease Analysis}
Brain disease analysis is distinct from that of other organ systems because of the brain's complex anatomical structure and functional organization~\citep{21}. It comprises many functionally heterogeneous regions interconnected by structural and functional pathways~\citep{22}. Neural network models have demonstrated strong capability in nonlinear modeling across diverse scientific domains~\citep{xu2022rent,xu2023coking,xu2023edible}, motivating a growing body of GNN-based methods that model the complex inter-regional interactions underlying brain diseases~\citep{braingnn1,braingnn3}. These approaches are commonly divided into population-level and individual-level graph methods~\citep{braingnn1}. Population-level methods model each subject as a node to capture inter-subject similarity, but they overlook subject-specific interactions among brain regions. Individual-level graphs, which construct a subject-specific network for each sample, have therefore become increasingly common. Representative methods include multi-scale graph learning with multi-resolution brain parcellations for disorder identification~\citep{chu2022multi}, and heterogeneous graph networks that fuse multiple functional connectivity patterns for psychiatric diagnosis~\citep{gu2025fc}. However, these methods still require complex brain parcellation as preprocessing, and they provide no mechanism to disentangle pathology-relevant structures from spurious ones. We address both limitations by adopting a MIL strategy that removes the reliance on atlas-based parcellation, and a disentanglement framework that explicitly separates the intrinsic and spurious subgraphs.

\begin{figure*}[t]
\centering
\includegraphics[width=\linewidth]{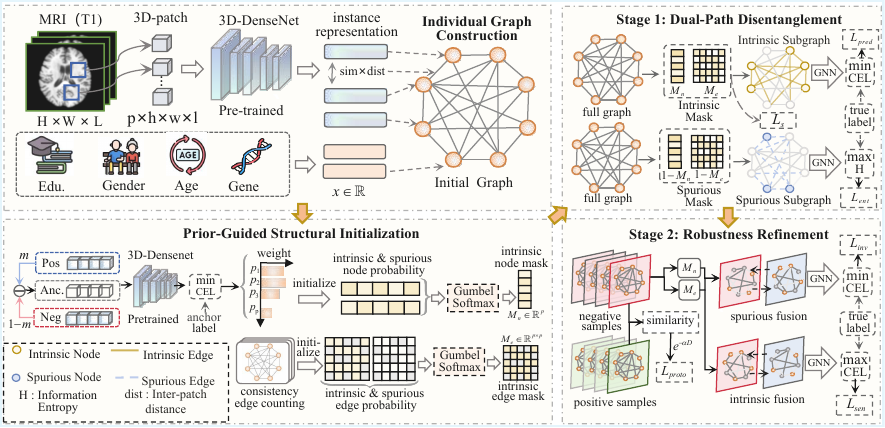}%
\caption{An overview of our proposed PRISM framework. The process begins with constructing an initial full graph from sMRI patches and clinical data. Subsequently, a three-stage progressive disentanglement strategy is employed: (1) A Structural Prior Initialization stage establishes a structural prior to guide the optimization; (2) A Dual-Path Disentanglement stage learns to separate the intrinsic and spurious subgraphs; and (3) A Robustness Refinement stage uses cross-sample intervention to actively refine the stability of the final intrinsic subgraph used for diagnosis.}
\label{fig:framework}
\end{figure*}

\subsection{Subgraph Learning in GNN}
Dense real-world graphs incur high computational cost and amplify over-smoothing in GNNs, which has motivated a substantial body of work on graph simplification~\citep{r0}. Existing approaches generally fall into three categories: graph pooling~\citep{r2}, graph pruning~\citep{r1}, and causal subgraph learning~\citep{r3}. Graph pooling compresses the original structure through node scoring or differentiable clustering, as exemplified by DiffPool~\citep{ying2018hierarchical}. These operations, however, are typically irreversible and may compromise the structural fidelity required for fine-grained node-level interpretation in medical diagnosis. Graph pruning instead preserves a discriminative skeleton by removing redundant nodes or edges~\citep{liu2023comprehensive}, but it typically optimizes for statistical discriminability rather than disentangling disease-relevant structures from spurious correlations. Causal subgraph learning further introduces causal inference principles to identify invariant graph patterns, with recent work exploring causal intervention \citep{guo2024causality} and counterfactual reasoning \citep{tan2022learning}. 
These methods rely on composite loss functions or hybrid network designs, which have proven effective for other medical imaging tasks~\citep{goceri2025efficient,goceri2026cfatrans}. For GNN subgraph discovery, however, imposing sparsity, discriminability, and invariance constraints simultaneously over the full combinatorial space makes optimization highly sensitive to initialization and difficult to stabilize.

This staged optimization idea has been widely explored in progressive learning, where decomposing a difficult problem into multiple stages often improves optimization in non-convex settings. For example, curriculum learning~\citep{bengio2009curriculum} orders training samples from easy to hard, while coarse-to-fine strategies~\citep{karras2018progressive,lin2017feature} progressively refine representation scale or input resolution. In subgraph disentanglement, however, the core difficulty is not sample or resolution granularity, but the coupling of multiple objectives within a large combinatorial search space. We therefore design a progressive framework that decomposes the disentanglement task into a sequence of coupled subproblems with progressively narrower search spaces and increasingly strong constraints.

\section{Method}
\label{sec:methods}

The overall architecture of our framework is illustrated in Fig.~\ref{fig:framework}. For each subject, we first construct a multi-instance graph from its sMRI and clinical data. A three-stage coarse-to-fine strategy, consisting of prior initialization, dual-path disentanglement, and robustness refinement, then progressively isolates the intrinsic subgraph. The training pipeline is summarized in Algorithm~\ref{alg:prism}.

\subsection{Multi-Instance Brain Graph Construction}

For each subject, we construct an individualized multi-instance graph $\mathcal{G}_{i}=(F_{i},A_{i})$ that integrates sMRI imaging and clinical information. The 3D sMRI volume is divided into $P$ patches, from which a pre-trained 3D-DenseNet extracts $d$-dimensional features, forming the image node feature matrix $\mathbf{F}_i^{\mathrm{img}} \in \mathbb{R}^{P \times d}$. Clinical variables are appended as $C$ additional nodes, yielding the final node feature matrix $\mathbf{F}_i \in \mathbb{R}^{(P+C) \times d}$.

The edge weight between two image nodes is defined by combining feature similarity and spatial proximity:
\begin{equation}
    A_{i}(j,k) = \cos(f_{i,j}^{img}, f_{i,k}^{img}) \cdot \exp\left(-\frac{\|c_{j}-c_{k}\|_2^2}{2\sigma^2}\right)
\end{equation}
where $f_{i,j}^{img}$ is the feature vector of node $j$, $c_{j}$ is its 3D spatial coordinate, and $\sigma$ is the bandwidth of the Gaussian kernel. These edges encode morphological co-variation and spatial proximity within the sMRI modality, and serve as a within-modality structural prior for GNN message passing.

\subsection{Prior-Guided Structural Initialization}

A fully connected graph yields a combinatorial search space too large for direct disentanglement, while naive thresholding cannot produce a stable structural consensus across subjects. We therefore pre-construct a prior subgraph through saliency node probing and cross-sample edge retention, which serves as the initialization for the subsequent disentanglement.

\subsubsection{Saliency Node Probing}
This module identifies an initial set of discriminative node priors. Specifically, we randomly select a positive sample $\mathbf{X}_i^+$ from the dataset and sample a corresponding negative sample $\mathbf{X}_i^-$ from the opposing class. We then define a learnable mixing weight vector $\mathbf{M} \in [0,1]^P$ (initialized to 0.5) to generate an adversarial mixed sample:
\begin{equation}
    \tilde{\mathbf{X}}_i = \mathbf{M} \odot \mathbf{X}_i^+ + (1-\mathbf{M}) \odot \mathbf{X}_i^-
\end{equation}

The mixed sample $\tilde{\mathbf{X}}_i$ is fed into a pre-trained 3D-DenseNet for classification. The optimization objective comprises a classification loss $\mathcal{L}_{cls}$ and a deviation penalty $\mathcal{L}_{dev}$:
\begin{equation}
    \mathcal{L}_{probe} = \mathcal{L}_{cls}(\hat{y}_i, y_i) + \lambda_{s}\mathcal{L}_{dev}(\mathbf{M})
\end{equation}
where $y_i$ denotes the label of the positive sample $\mathbf{X}_i^+$, $\lambda_{s}$ controls the regularization strength, and the deviation penalty is defined as:
\begin{equation}
    \mathcal{L}_{dev}(\mathbf{M}) = \sum_{j=1}^{P}(M_j - 0.5)^2
\end{equation}
Under the regularization $\mathcal{L}_{\mathrm{dev}}$, only patches carrying strong discriminative signals produce sufficient gradients to drive their weights away from $0.5$ toward $0$ or $1$, whereas non-discriminative patches remain near the neutral midpoint. These polarized weights highlight diagnostically relevant regions and provide a reliable structural prior for subsequent optimization.

\subsubsection{Consistent Structure Identification}

This strategy aims to capture stable topological patterns shared across individual graphs. Specifically, utilizing the training set of $N$ samples, we construct an individual sparse adjacency matrix $\mathcal{A}^{(i)}$ for each subject. Let $e_{jk}^{(i)} \in \{0,1\}$ indicate whether an edge exists between nodes $j$ and $k$ in sample $i$. We construct a global edge prior mask $M_E^{init}$ by filtering out low-frequency connections:
\begin{equation}
    M_E^{init}[j,k] = \mathbbm{I}\left( \frac{1}{N} \sum_{i=1}^{N} e_{jk}^{(i)} > \eta \right)
\end{equation}

where $\eta$ is the frequency threshold. This filtering removes sporadic noise connections and yields a shared topological skeleton across subjects.

\subsection{Dual-Path Subgraph Disentanglement}
We disentangle the initial graph into an intrinsic subgraph that carries the discriminative signals for classification and a spurious subgraph that captures the task-irrelevant complement (e.g., acquisition variability or non-pathological anatomical differences).
Guided by the prior from the previous stage, we initialize the node mask logits $\mathbf{N}$ and edge mask logits $\mathbf{E}$. Entries in $\mathbf{N}$ corresponding to probed saliency nodes receive higher initial values, while $\mathbf{E}$ remains learnable only at positions retained by the consistency filter. To enable end-to-end discrete mask optimization, we apply the Gumbel-Softmax sampling function $f_{\mathrm{gum}}(\cdot, \tau)$ to produce differentiable binary masks:
\begin{equation}
    \mathbf{M}_V, \mathbf{M}_E = f_{\mathrm{gum}}(\mathbf{N}, \mathbf{E}, \tau)
\end{equation}
where $\tau$ is the temperature. The complementary design ($\mathbf{M}_V$ for the intrinsic path and $1 - \mathbf{M}_V$ for the spurious path) enforces a unique assignment of each node to exactly one partition, enabling end-to-end joint optimization.

\subsubsection{Intrinsic Path} This path extracts the subgraph that preserves discriminative information for classification. The intrinsic subgraph $\mathcal{G}^{\mathrm{int}}_i$ is constructed by applying $\mathbf{M}_V$ and $\mathbf{M}_E$ to the node features and the adjacency matrix, respectively. The classification accuracy is optimized by minimizing the cross-entropy loss:
\begin{equation}
    \mathbf{H}^{\mathrm{int}}_i = \mathrm{GCN}(\mathbf{F}_i \odot \mathbf{M}_V,\; \mathbf{A}_i \odot \mathbf{M}_E)
\end{equation}
\begin{equation}
    \mathcal{L}_{\mathrm{pred}} = \mathcal{L}_{\mathrm{CE}}\bigl(f_\omega(g_\theta(\mathbf{H}^{\mathrm{int}}_i)),\; y_i\bigr)
\end{equation}
To discourage the intrinsic path from absorbing weakly discriminative nodes or edges, we add an $\ell_1$ sparsity regularizer $\mathcal{L}_s$ on the masks:
\begin{equation}
    \mathcal{L}_s = \|\mathbf{M}_V\|_1 + \|\mathbf{M}_E\|_1
\end{equation}

\subsubsection{Spurious Path} The spurious subgraph $\mathcal{G}_i^{\mathrm{spu}}$ is defined by the complementary masks $(1 - \mathbf{M}_V)$ and $(1 - \mathbf{M}_E)$, covering the task-irrelevant part of the graph. An ideal spurious subgraph should carry no stable discriminative signal with respect to the class labels. We therefore maximize the Shannon entropy of its prediction distribution:
\begin{equation}
    \mathbf{H}^{\mathrm{spu}}_i = \mathrm{GCN}\bigl(\mathbf{F}_i \odot (1-\mathbf{M}_V),\; \mathbf{A}_i \odot (1-\mathbf{M}_E)\bigr)
\end{equation}
\begin{equation}
    \mathcal{L}_{\mathrm{ent}} = -\mathcal{H}\bigl(f_\omega(g_\theta(\mathbf{H}^{\mathrm{spu}}_i))\bigr)
\end{equation}
where $\mathcal{H}(\cdot)$ is the Shannon entropy. Under the sparsity constraint alone, the model may capture only a subset of discriminative patterns and leave residual signals in the spurious path. Maximizing $\mathcal{H}$ forces the spurious prediction toward a uniform distribution, which in turn pushes any remaining discriminative signal back into the intrinsic path.

\subsubsection{Disentanglement Objective}
\label{sec:joint_objective}

The combined mask-level objective for Stage~1 is formulated as:
\begin{equation}
    \mathcal{L}_{\mathrm{mask}}^{\mathrm{S1}} = \mathcal{L}_{\mathrm{pred}} + \mathcal{L}_{\mathrm{ent}} + \lambda_s \mathcal{L}_s
\end{equation}
where $\lambda_s$ controls the sparsity penalty.
The complementary mask design inherently aligns the gradients of $\mathcal{L}_{\mathrm{pred}}$ and $\mathcal{L}_{\mathrm{ent}}$ with respect to the shared mask logits. Consider a node $j$ carrying discriminative information. Minimizing $\mathcal{L}_{\mathrm{pred}}$ on $\mathcal{G}^{\mathrm{int}}_i$ generates a gradient driving $M_V^{(j)} \to 1$, retaining this node within the intrinsic path. Simultaneously, maximizing the entropy of $\mathcal{G}^{\mathrm{spu}}_i$ also drives $M_V^{(j)} \to 1$, as excluding a discriminative node from the spurious partition (where $1-M_V^{(j)} \to 0$) pushes the spurious prediction closer to a uniform distribution. Conversely, for a non-discriminative node, both objectives favor $M_V^{(j)} \to 0$. The two losses therefore produce aligned rather than competing gradients on the shared mask logits.

\subsection{Robustness Refinement via Prototype-Guided Fusion}
\begin{figure}[pos=t]
  \centering
  \includegraphics[width=\linewidth]{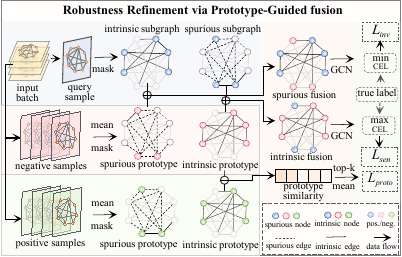}
  \caption{Schematic illustration of the Stage 2 Robustness Refinement module. This module enforces subgraph reliability through cross-sample fusion, utilizing Spurious Fusion Graphs for invariance testing and Intrinsic Fusion Graphs for sensitivity testing.}
  \label{fig:stage3_mechanism}
\end{figure}

The dual-path disentanglement in Stage~1 yields a reasonable initial partition, yet the loss signals $\mathcal{L}_{\mathrm{pred}}$ and $\mathcal{L}_{\mathrm{ent}}$ are computed on individual samples and cannot reliably detect subtle misassignments. A small number of misassigned nodes produces negligible changes in either objective, leaving the masks in a locally suboptimal state. Stage~2 addresses this by drawing on the invariance principle~\cite{arjovsky2019invariant}, under which a correctly identified subgraph should yield stable predictions regardless of how its complement is perturbed. Concretely, we substitute one partition component with cross-subject negative-class prototypes, with the choice of component governed by the current masks $(\mathbf{M}_V, \mathbf{M}_E)$. The resulting prediction shift is then fed back to update the masks, so that the fused graphs serve as a reliability test on the current partition rather than a generic input perturbation (Fig.~\ref{fig:stage3_mechanism}).

\subsubsection{Spurious Fusion Graph}
This module rectifies the potential leakage of discriminative structures into the spurious partition. We replace the spurious components with the negative-class prototype while preserving the intrinsic subgraph. If the partition is accurate, this replacement merely substitutes non-discriminative content and the prediction should remain stable. However, if discriminative nodes are misassigned to the spurious partition, the substitution injects opposing-class evidence into the graph, producing a much stronger prediction disturbance than the entropy signal in Stage~1 can detect. Specifically, we compute the feature prototypes (class-wise means) within each batch: $P_c = \frac{1}{|B_c|}\sum_{i \in B_c} X_i$. For a query sample $\mathcal{G}_i$, we preserve its intrinsic nodes $\mathbf{F}_i \odot \mathbf{M}_V$ while replacing the spurious components with the negative-class prototype $P_{neg}$, constructing the spurious fusion features $X_{spu}$:
\begin{equation}
    X_{spu} = X_i \odot M_V + P_{neg} \odot (1 - M_V)
\end{equation}
Furthermore, the intrinsic edge mask $\mathbf{M}_E$ functions as a critical mechanism to block the propagation of the injected features. If $\mathbf{M}_E$ fails to sever the connections between intrinsic and spurious nodes, the introduced negative-class features will propagate to the intrinsic subgraph, corrupting the prediction. Consequently, minimizing the Invariance Loss between the predicted distribution and the original label $y_i$ compels the optimization of $\mathbf{M}_E$ to prune unreasonable cross-region connections:  
\begin{equation}
    \mathcal{L}_{inv} = \mathcal{L}_{CE}(f(G(X_{spu}, \mathbf{A} \odot \mathbf{M}_E)), y_i)
\end{equation}

\subsubsection{Intrinsic Fusion Graph}
As a complementary structural test, we replace the intrinsic nodes with the negative-class prototype while retaining the spurious background. If the intrinsic subgraph truly captures the class-defining features, this substitution should force the prediction to reverse:
\begin{equation}
    X_{int} = P_{neg} \odot \mathbf{M}_V + X_i \odot (1 - \mathbf{M}_V)
\end{equation}
If the intrinsic subgraph has indeed captured the core class-defining features, this replacement should trigger a strong feature conflict, leading to a prediction reversal. We reinforce this effect via a Sensitivity Loss:
\begin{equation}
    \mathcal{L}_{sen} = \mathcal{L}_{CE}(f(G(X_{int}, A \odot M_E)), 1 - y_i)
\end{equation}

Prediction reversal requires two conditions: the intrinsic subgraph must contain genuinely discriminative structures, and the spurious background must be free of residual class signals that could override the substitution. A high $\mathcal{L}_{\mathrm{sen}}$ therefore flags an incomplete partition and drives the model to concentrate all core diagnostically relevant features in the intrinsic path.

\begin{algorithm}[!t]
\caption{The PRISM Training Algorithm}\label{alg:prism}
\begin{algorithmic}[1]
\small
\Require sMRI data $\{X_i\}$, clinical features, and labels $\{y_i\}$
\Ensure Learned masks $M_V, M_E$ and GNN parameters $\theta$
\State Construct graphs $G_i = (F_i, A_i)$ for each subject.

\Statex \textit{\# Prior-Guided Structure Initialization}
\For{each sample pair $(X_i^+, X_i^-)$}
    \State Optimize probing weights: $\mathcal{L}_{\text{probe}} = \mathcal{L}_{\text{cls}} + \lambda_{s} \mathcal{L}_{\text{dev}}$.
\EndFor
\State Extract structural priors $V_c$ and $M_E^{init}$.

\Statex \textit{\# Stage 1: Dual-Path Disentanglement}
\State Initialize logits $\mathbf{N}, \mathbf{E}$ with priors.
\For{each training iteration}
    \State Sample masks $M_V, M_E$ and build $G_i^{\text{int}}, G_i^{\text{spu}}$.
    \State Update masks: $\min \mathcal{L}_{\text{pred}} + \mathcal{L}_{\text{ent}} + \lambda_s\mathcal{L}_s$.
    \State Update GNN: $\min \mathcal{L}_{\text{pred}}$.
\EndFor

\Statex \textit{\# Stage 2: Robustness Refinement}
\For{each training iteration}
    \State Build fusion graphs $G^{\text{spu}}, G^{\text{int}}$ via prototypes.
    \State Update masks: $\min \mathcal{L}_{\text{pred}} + \mathcal{L}_{\text{inv}} + \mathcal{L}_{\text{sen}} + \mathcal{L}_{\text{proto}}$.
    \State Update GNN: $\min \mathcal{L}_{\text{pred}} + \mathcal{L}_{\text{inv}}$.
\EndFor
\State \Return $M_V, M_E$, and $\theta$.
\end{algorithmic}
\end{algorithm}

\subsubsection{Prototype Contrastive Loss}
Without an explicit sparsity constraint, the model may trivially retain most nodes to pass the fusion tests by brute force, defeating the disentanglement purpose. We therefore introduce a prototype contrastive loss that penalizes the retention of weakly discriminative nodes. For each node position $j$, we compute the inter-class prototype distance $D^{(j)} = \left\| \mathbf{P}_{\mathrm{pos}}^{(j)} - \mathbf{P}_{\mathrm{neg}}^{(j)} \right\|_2$. A node that is retained ($M_V^{(j)} \approx 1$) but exhibits negligibly small $D^{(j)}$ has weak class-separability and should be suppressed. We compute the loss exclusively for the top $k\%$ of nodes with the lowest discriminability, driving the model to progressively eliminate marginal features:
\begin{equation}
    \mathcal{L}_{proto} = \frac{1}{| \mathcal{S}_{topk} |} \sum_{j \in \mathcal{S}_{topk}} M_V^{(j)} \cdot \exp(-\alpha \cdot D^{(j)})
\end{equation}
where $\alpha$ is a scaling factor, and $\mathcal{S}_{topk}$ denotes the set of nodes with the lowest discriminability.

\subsubsection{Refinement Objective}
\label{sec:joint_objective_s2}
The combined mask-level objective for Stage~2 is formulated as:
\begin{equation}
    \mathcal{L}_{\mathrm{mask}}^{\mathrm{S2}} = \mathcal{L}_{\mathrm{pred}} + \mathcal{L}_{\mathrm{inv}} + \mathcal{L}_{\mathrm{sen}} + \mathcal{L}_{\mathrm{proto}}
\end{equation}
Compared with Stage~1, the entropy term $\mathcal{L}_{\mathrm{ent}}$ is replaced by the invariance and sensitivity losses ($\mathcal{L}_{\mathrm{inv}}$, $\mathcal{L}_{\mathrm{sen}}$), which provide stronger supervisory signals through cross-sample feature substitution rather than single-sample entropy estimation. The prototype contrastive loss $\mathcal{L}_{\mathrm{proto}}$ further prevents mask oversaturation by explicitly penalizing the retention of discriminatively weak nodes.

\begin{table}[htbp]
\centering
\caption{Dataset Demographics}
\label{tab:demographics}

\resizebox{\columnwidth}{!}{
    \begin{threeparttable}
        \begin{tabular}{llccc}
        \toprule
        \textbf{Dataset} & \textbf{Group} & \textbf{M/F} & \textbf{Age (Mean)} & \textbf{MMSE (Mean)} \\
        \midrule
        \multirow{3}{*}{ADNI-1} & NC & 123/138 & 76.25 & 29.13 \\
                               & MCI & 135/91 & 74.92 & 26.96 \\
                               & AD & 141/138 & 76.29 & 22.44 \\
        \midrule
        \multirow{2}{*}{OASIS-2} & NC & 64/142 & 77.15 & 29.22 \\
                                & MCI & 73/50 & 77.38 & 26.35 \\
        \bottomrule
        \end{tabular}
    \end{threeparttable}
}
\end{table}

\begin{table*}[!t]
\centering
\caption{Performance Comparison on the ADNI-1 Dataset (NC vs.\ AD)}
\label{tab:adni_comparison}
\resizebox{\textwidth}{!}{
    \begin{threeparttable}
        \begin{tabular}{lcccccc}
        \toprule
        \textbf{Method} & \textbf{ACC (\%)} & \textbf{AUC (\%)} & \textbf{Recall (\%)} & \textbf{Precision (\%)} & \textbf{F1-Score (\%)} & \textbf{Specificity (\%)} \\
        \midrule
        GCN$^{*}$\citep{kipf2016semi} & $90.74 \pm 3.41$ & $96.73 \pm 0.99$ & $90.69 \pm 6.90$ & $91.52 \pm 3.59$ & $90.92 \pm 3.59$ & $90.80 \pm 4.12$ \\
        GAT\citep{velivckovic2017graph} & $90.19 \pm 3.34$ & $96.31 \pm 1.41$ & $88.92 \pm 7.08$ & $92.00 \pm 3.03$ & $90.24 \pm 3.62$ & $91.57 \pm 3.34$ \\
        GFNet\citep{GFNet} & $80.56 \pm 1.85$ & $89.02 \pm 2.87$ & $79.03 \pm 10.46$ & $81.94 \pm 4.51$ & $78.58 \pm 4.76$ & $82.43 \pm 7.90$ \\
        I$^2$GCN\citep{chen2022instance} & $89.07 \pm 4.45$ & $96.59 \pm 1.48$ & $93.19 \pm 5.60$ & $87.67 \pm 8.42$ & $88.88 \pm 4.82$ & $84.64 \pm 12.25$ \\
        DGLC\citep{xiao2022dual} & $88.89 \pm 3.46$ & $93.32 \pm 3.53$ & $88.72 \pm 4.57$ & $89.71 \pm 7.06$ & $88.99 \pm 3.81$ & $89.96 \pm 6.57$ \\
        ADDFormer\citep{kushol2022addformer} & $77.91 \pm 4.12$ & $81.40 \pm 7.44$ & $84.62 \pm 3.18$ & $71.74 \pm 4.55$ & $77.65 \pm 5.13$ & $72.34 \pm 7.26$ \\
        M3T\citep{M3T} & $83.52 \pm 5.83$ & $91.99 \pm 3.99$ & $79.89 \pm 12.28$ & $88.38 \pm 5.37$ & $83.26 \pm 5.97$ & $87.10 \pm 11.45$ \\
        MMRN\citep{MMRN} & $80.74 \pm 4.87$ & $89.40 \pm 5.79$ & $83.53 \pm 8.39$ & $81.91 \pm 10.79$ & $81.87 \pm 3.18$ & $77.75 \pm 16.16$ \\
        AAGN\citep{AAGN} & $87.96 \pm 2.80$ & $95.17 \pm 1.73$ & $88.89 \pm 2.36$ & $88.14 \pm 4.39$ & $88.44 \pm 2.55$ & $86.99 \pm 5.17$ \\
        3D-ViT(MAE)\citep{kunanbayev2024training} & $83.33 \pm 3.36$ & $91.33 \pm 2.34$ & $84.21 \pm 3.72$ & $83.76 \pm 4.10$ & $83.93 \pm 3.20$ & $82.37 \pm 4.93$ \\
        SGCN\citep{SGCN} & $82.59 \pm 2.95$ & $89.72 \pm 3.00$ & $83.53 \pm 5.19$ & $83.42 \pm 5.03$ & $83.23 \pm 2.61$ & $81.60 \pm 7.77$ \\
        nn-Mamba$^{*}$\citep{gong2025nnmamba} & $91.20 \pm 4.17$ & \textbf{97.85 $\pm$ 0.88} & $88.38 \pm 9.81$ & \textbf{94.38 $\pm$ 1.27} & $90.92 \pm 4.65$ & \textbf{94.30 $\pm$ 1.85} \\
        PRGNN$^{*}$\citep{PRGNN} & $90.19 \pm 2.39$ & $96.68 \pm 1.12$ & $90.68 \pm 3.64$ & $90.87 \pm 5.53$ & $90.57 \pm 1.95$ & $89.66 \pm 7.15$ \\
        \midrule
        \textbf{PRISM (Ours)} & \textbf{92.78 $\pm$ 1.37} & $97.62 \pm 0.65$ & \textbf{93.06 $\pm$ 1.23} & $92.67 \pm 3.04$ & \textbf{93.55 $\pm$ 2.39} & $91.96 \pm 3.68$ \\
        \bottomrule
        \end{tabular}
        \begin{tablenotes}[flushleft, para]
        \item Values are reported as mean $\pm$ std (\%) from 5-fold cross-validation. Best results per metric are shown in \textbf{bold}. $^{*}$ marks the top-3 baselines by ACC; their Bonferroni-corrected $p$-values from paired $t$-tests against PRISM (10 independent runs $\times$ 5-fold) are $4.0 \times 10^{-3}$ (GCN), $8.2 \times 10^{-3}$ (nn-Mamba), and $1.4 \times 10^{-4}$ (PRGNN), respectively.
        \end{tablenotes}
    \end{threeparttable}
}
\end{table*}

\section{Experiments}

\subsection{Dataset and Preprocessing}
We validated our method on two publicly available datasets: the \textbf{ADNI-1} \citep{jack2008alzheimer} and \textbf{OASIS-2} \citep{marcus2010open}. The ADNI-1 cohort consists of 766 subjects, including 261 cognitively normal (NC) individuals, 226 patients with Mild Cognitive Impairment (MCI), and 279 patients with AD. The OASIS-2 cohort comprises 324 subjects, including 185 NC individuals and 139 patients with MCI. Table~\ref{tab:demographics} presents the demographic information for the two datasets.
An identical preprocessing pipeline was applied to both datasets. For the sMRI data, we first applied a standard preprocessing pipeline, including gradient warping correction (GradWarp), B1 field inhomogeneity correction, N3 correction, and intensity normalization. Subsequently, we performed skull stripping using the deep learning-based brain extraction tool HD-BET \citep{HD-BET}, followed by registration to the MNI152 1mm template and spatial smoothing with a 3$\times$3$\times$3 mm$^3$ Gaussian kernel via the SPM12 \citep{SPM12} toolbox. The processed data were resampled to a uniform size of 144$\times$192$\times$144 and further partitioned into 288 cubic patches of 24$\times$24$\times$24 dimensions, serving as the basic units for multiple instance learning. For clinical information, we employed multiple imputation techniques to handle missing values and applied standardization.

\subsection{Implementation and Training Details}

The proposed PRISM framework was implemented based on the PyTorch library, and all experiments were conducted on a single NVIDIA A30 GPU.

\textit{Patch Encoder Pre-training:}  In our multi-instance learning framework, we designed a customized lightweight 3D-DenseNet to serve as the patch encoder. To initialize this backbone, we employed a patch masking strategy, where a random proportion of input patches were masked during training. This strategy compels the network to learn global and more evenly distributed feature representations, preventing it from over-relying on a few highly discriminative patches.

\textit{Graph Construction and Training Details:} After pre-training, the weights of the backbone network were frozen. The encoder was then used to transform each $24 \times 24 \times 24$ patch into a 28-dimensional feature vector, forming a 292-node graph for each subject. Following an initial graph sparsification step, the resulting graphs used for training contained an average of 1,296 edges. During training, we used a batch size of 24. The GNN was optimized using AdamW (weight decay set to 0.01), while the mask employed an SGD optimizer (weight decay set to $5 \times 10^{-4}$) to mitigate potential instability in structural evolution. The learning rate for the GNN and the classifier was set to $3 \times 10^{-4}$. To encourage thorough exploration of the subgraph space, we used a higher learning rate (1.0) for the mask parameters. The key regularization hyperparameter $\lambda_s$ was set to 0.15, while the weights for invariance and sensitivity losses were set to 0.5 and 0.25, respectively, with other terms set to 1.0.

\textit{Evaluation:} The performance of all models was evaluated using a five-fold cross-validation scheme with a 3:1:1 split ratio for the training, validation, and testing sets. The folds were generated using StratifiedKFold based on diagnostic labels and MMSE-based strata, in order to preserve both class proportions and disease severity across splits. We further examined the fold-wise distributions of age, sex, and education, and found no significant differences across folds. Critically, the final diagnostic predictions were based exclusively on the learned intrinsic subgraph to validate its effectiveness under a sparse representation.

\textit{Data Leakage Control:} All label-dependent or statistics-dependent operations, including saliency node probing, cross-sample edge prior construction, class-prototype computation, and clinical-variable standardization, are performed strictly within the training partition of each fold. Validation data are used only for model selection, and test data are never used for tuning, prior construction, node selection, or prototype computation. MMSE is used only for fold stratification and is not used by the model during training or inference.

\begin{figure}[pos=t]
    \centering
    \includegraphics[width=\columnwidth]{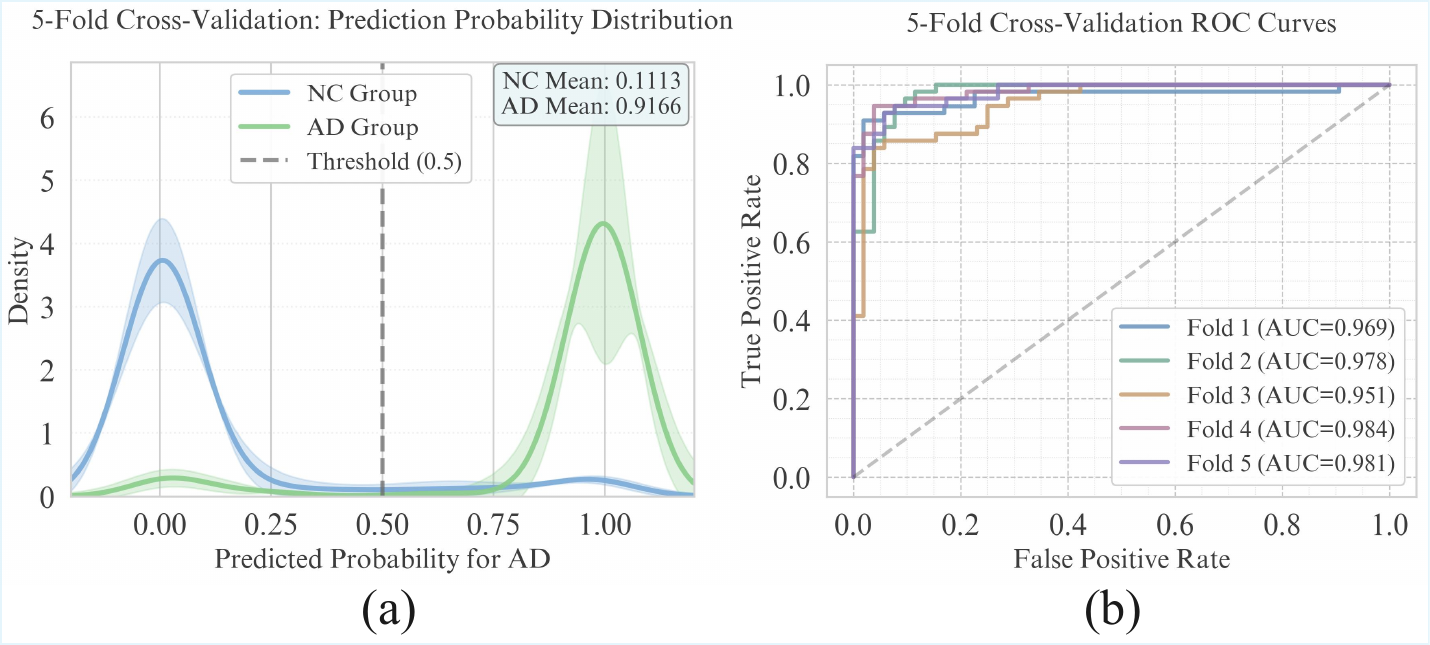}
    \caption{Diagnostic performance evaluation (NC vs. AD). (a) KDE plot of predicted probabilities, where the y-axis denotes probability density. Shaded areas indicate the standard deviation across 5 folds. (b) ROC curves across five folds.}  
    \label{fig:ncad_performance}
\end{figure}

\begin{table*}[!t]
\centering
\caption{Performance Comparison on the ADNI-1 Dataset (MCI vs.\ AD)}
\label{tab:mci_ad_comparison}
\resizebox{\textwidth}{!}{
    \begin{threeparttable}
        \begin{tabular}{lcccccc}
        \toprule
        \textbf{Method} & \textbf{ACC (\%)} & \textbf{AUC (\%)} & \textbf{Recall (\%)} & \textbf{Precision (\%)} & \textbf{F1-Score (\%)} & \textbf{Specificity (\%)} \\
        \midrule
        GCN\citep{kipf2016semi} & $74.06 \pm 7.23$ & $83.52 \pm 5.82$ & $72.03 \pm 11.07$ & $79.59 \pm 7.19$ & $75.06 \pm 8.01$ & $76.62 \pm 10.21$ \\
        GAT$^{*}$\citep{velivckovic2017graph} & $77.03 \pm 6.90$ & $85.48 \pm 5.10$ & $75.64 \pm 10.24$ & $82.52 \pm 8.77$ & $78.24 \pm 7.22$ & $78.85 \pm 13.02$ \\
        GFNet$^{*}$\citep{GFNet} & $78.02 \pm 1.15$ & \textbf{87.97 $\pm$ 1.19} & $78.60 \pm 5.96$ & $82.03 \pm 5.25$ & $77.62 \pm 1.85$ & $77.72 \pm 9.00$ \\
        I$^2$GCN\citep{chen2022instance} & $64.75 \pm 4.29$ & $84.98 \pm 5.80$ & \textbf{95.71 $\pm$ 3.24} & $61.82 \pm 3.28$ & $57.23 \pm 7.41$ & $26.62 \pm 10.28$ \\
        DGLC\citep{xiao2022dual} & $66.14 \pm 2.61$ & $66.42 \pm 4.84$ & $63.80 \pm 5.18$ & $72.06 \pm 3.76$ & $67.44 \pm 2.75$ & $68.74 \pm 7.97$ \\
        ADDFormer\citep{kushol2022addformer} & $76.61 \pm 5.31$ & $85.60 \pm 5.81$ & $80.24 \pm 9.67$ & $75.98 \pm 4.64$ & $77.81 \pm 5.82$ & $72.69 \pm 6.37$ \\
        M3T\citep{M3T} & $54.20 \pm 8.23$ & $70.26 \pm 9.65$ & $71.09 \pm 41.18$ & $45.82 \pm 26.35$ & $55.11 \pm 31.07$ & $36.11 \pm 38.32$ \\
        MMRN\citep{MMRN} & $62.57 \pm 6.55$ & $75.26 \pm 7.25$ & $84.63 \pm 19.45$ & $64.62 \pm 11.36$ & $71.12 \pm 3.97$ & $35.46 \pm 35.50$ \\
        AAGN\citep{AAGN} & $65.94 \pm 5.62$ & $74.69 \pm 6.67$ & $71.00 \pm 10.19$ & $71.01 \pm 9.67$ & $69.68 \pm 3.14$ & $59.81 \pm 22.27$ \\
        3D-ViT(MAE)$^{*}$\citep{kunanbayev2024training} & $76.53 \pm 2.29$ & $84.33 \pm 2.01$ & $76.48 \pm 3.92$ & $80.52 \pm 2.67$ & $78.13 \pm 2.55$ & $76.59 \pm 4.06$ \\
        SGCN\citep{SGCN} & $64.16 \pm 9.21$ & $72.88 \pm 4.66$ & $63.86 \pm 30.23$ & $75.24 \pm 12.89$ & $60.21 \pm 26.70$ & $64.67 \pm 19.25$ \\
        nn-Mamba\citep{gong2025nnmamba} & $71.88 \pm 7.48$ & $83.94 \pm 5.17$ & $70.38 \pm 21.48$ & $78.89 \pm 15.91$ & $71.28 \pm 12.06$ & $75.23 \pm 24.08$ \\
        PRGNN\citep{PRGNN} & $76.04 \pm 4.72$ & $85.56 \pm 6.57$ & $78.85 \pm 10.29$ & $72.55 \pm 6.08$ & $78.18 \pm 5.38$ & $78.12 \pm 2.96$ \\
        \midrule
        \textbf{PRISM (Ours)} & \textbf{80.28 $\pm$ 6.23} & $86.77 \pm 4.76$ & $80.75 \pm 5.94$ & \textbf{83.38 $\pm$ 6.97} & \textbf{81.91 $\pm$ 5.62} & \textbf{79.74 $\pm$ 9.34} \\
        \bottomrule
        \end{tabular}
        \begin{tablenotes}[flushleft, para]
        \item Values are reported as mean $\pm$ std (\%) from 5-fold cross-validation. Best results per metric are shown in \textbf{bold}. $^{*}$ marks the top-3 baselines by ACC; their Bonferroni-corrected $p$-values from paired $t$-tests against PRISM (10 independent runs $\times$ 5-fold) are $1.5 \times 10^{-5}$ (GAT), $1.8 \times 10^{-4}$ (GFNet), and $2.8 \times 10^{-3}$ (3D-ViT), respectively.
        \end{tablenotes}
    \end{threeparttable}
}
\end{table*}

\begin{table*}[!t]
\centering
\caption{Performance Comparison on the OASIS-2 Dataset (NC vs.\ MCI)}
\label{tab:target_dataset_comparison}
\resizebox{\textwidth}{!}{
    \begin{threeparttable}
        \begin{tabular}{lcccccc}
        \toprule
        \textbf{Method} & \textbf{ACC (\%)} & \textbf{AUC (\%)} & \textbf{Recall (\%)} & \textbf{Precision (\%)} & \textbf{F1-Score (\%)} & \textbf{Specificity (\%)} \\
        \midrule
        GCN$^{*}$\citep{kipf2016semi} & $76.55 \pm 6.00$ & $86.81 \pm 4.99$ & $76.19 \pm 10.70$ & $71.75 \pm 7.38$ & $73.45 \pm 6.77$ & $76.76 \pm 7.94$ \\
        GAT$^{*}$\citep{velivckovic2017graph} & $77.18 \pm 7.45$ & $87.34 \pm 4.94$ & \textbf{76.27 $\pm$ 9.17} & $73.31 \pm 10.70$ & $74.31 \pm 7.95$ & $77.84 \pm 11.26$ \\
        GFNet\citep{GFNet} & $75.55 \pm 5.57$ & $80.82 \pm 9.37$ & $67.34 \pm 13.83$ & $76.19 \pm 7.35$ & $68.14 \pm 8.62$ & $83.32 \pm 5.60$ \\
        I$^2$GCN\citep{chen2022instance} & $74.69 \pm 4.26$ & $80.88 \pm 4.43$ & $56.93 \pm 12.98$ & $79.26 \pm 7.83$ & $72.54 \pm 5.90$ & $88.11 \pm 7.44$ \\
        DGLC\citep{xiao2022dual} & $67.26 \pm 3.36$ & $57.92 \pm 11.25$ & $47.00 \pm 22.80$ & $63.66 \pm 8.44$ & $50.68 \pm 21.98$ & $81.37 \pm 9.96$ \\
        ADDFormer\citep{kushol2022addformer} & $71.15 \pm 1.94$ & $64.23 \pm 5.94$ & $63.39 \pm 34.93$ & $63.68 \pm 4.63$ & $58.70 \pm 21.02$ & $73.15 \pm 18.57$ \\
        M3T\citep{M3T} & $66.56 \pm 7.54$ & $79.36 \pm 4.14$ & $36.42 \pm 37.19$ & $43.72 \pm 40.70$ & $37.87 \pm 35.37$ & \textbf{88.84 $\pm$ 13.57} \\
        MMRN\citep{MMRN} & $68.79 \pm 11.83$ & $77.28 \pm 10.98$ & $45.71 \pm 31.48$ & $56.51 \pm 34.43$ & $49.90 \pm 31.59$ & $85.95 \pm 11.04$ \\
        AAGN\citep{AAGN} & $72.21 \pm 8.90$ & $80.78 \pm 5.63$ & $56.08 \pm 21.17$ & $71.27 \pm 11.67$ & $61.09 \pm 18.57$ & $84.32 \pm 7.91$ \\
        3D-ViT(MAE)\citep{kunanbayev2024training} & $69.77 \pm 9.96$ & $77.73 \pm 8.07$ & $55.50 \pm 26.66$ & $67.07 \pm 12.25$ & $57.76 \pm 20.65$ & $80.54 \pm 8.27$ \\
        SGCN\citep{SGCN} & $61.68 \pm 11.28$ & $64.78 \pm 12.32$ & $55.26 \pm 19.25$ & $55.50 \pm 15.69$ & $54.53 \pm 15.19$ & $66.49 \pm 12.40$ \\
        nn-Mamba\citep{gong2025nnmamba} & $60.16 \pm 5.92$ & $66.34 \pm 3.46$ & $45.41 \pm 15.80$ & $53.07 \pm 4.88$ & $63.24 \pm 3.60$ & $45.41 \pm 15.80$ \\
        PRGNN$^{*}$\citep{PRGNN} & $79.33 \pm 5.35$ & $85.69 \pm 4.38$ & $76.24 \pm 8.27$ & $75.77 \pm 5.66$ & $75.77 \pm 6.82$ & $81.62 \pm 4.65$ \\
        \midrule
        \textbf{PRISM (Ours)} & \textbf{81.19 $\pm$ 6.79} & \textbf{88.34 $\pm$ 5.79} & $76.24 \pm 8.27$ & \textbf{80.28 $\pm$ 10.28} & \textbf{77.78 $\pm$ 7.06} & $84.86 \pm 10.40$ \\
        \bottomrule
        \end{tabular}
        \begin{tablenotes}[flushleft, para]
        \item Values are reported as mean $\pm$ std (\%) from 5-fold cross-validation. Best results per metric are shown in \textbf{bold}. $^{*}$ marks the top-3 baselines by ACC; their Bonferroni-corrected $p$-values from paired $t$-tests against PRISM (10 independent runs $\times$ 5-fold) are $1.35 \times 10^{-5}$ (GCN), $1.95 \times 10^{-6}$ (GAT), and $5.6 \times 10^{-2}$ (PRGNN), respectively.
        \end{tablenotes}
    \end{threeparttable}
}
\end{table*}

\subsection{Comparison with Other Methods}

\subsubsection{Comparison Methods} We conducted a comparative analysis against state-of-the-art methods, which can be grouped into three categories: 1) CNN-based models: \textbf{AAGN} \citep{AAGN}, \textbf{GFNet} \citep{GFNet}, and \textbf{MMRN} \citep{MMRN}; 2) GNN-based methods: \textbf{GCN} \citep{kipf2016semi}, \textbf{GAT} \citep{velivckovic2017graph}, \textbf{I$^2$GCN} \citep{chen2022instance}, \textbf{DGLC} \citep{xiao2022dual}, \textbf{SGCN} \citep{SGCN} and \textbf{PRGNN} \citep{PRGNN}; Sequence-based models: \textbf{3D-ViT (MAE)} \citep{kunanbayev2024training}, \textbf{ADDFormer} \citep{kushol2022addformer}, \textbf{nn-Mamba} \citep{gong2025nnmamba}, and \textbf{M3T} \citep{M3T}. Specifically, AAGN is an anatomy-aware gated network that leverages brain atlases to guide the extraction of region-specific features; GFNet transforms images into the frequency domain to capture long-range dependencies across spatial locations; MMRN employs multi-template self-supervised learning for feature extraction and removes confounding factors such as age and sex through weakly supervised learning; I$^2$GCN is an instance importance-aware graph convolutional network for efficient 3D medical diagnosis; DGLC jointly learns from individual and feature graphs to enhance generalization; SGCN learns sparse importance probabilities to identify disease-related brain regions and connectivity patterns from multi-modal neuroimaging data; PRGNN constructs multiple graphs using multi-level brain ROI features extracted from different CNN layers as node representations. For the sequence-based models, 3D-ViT(MAE) is a 3D Vision Transformer that employs self-supervised pre-training to improve performance in small-sample settings; ADDFormer is a 2D vision transformer model that fuses spatial and frequency domain features; and nnMamba is a novel architecture that fuses CNNs with State Space Models (SSMs), combining capabilities for both local perception and long-range modeling; M3T feeds feature-map sequences from three anatomical views into a Transformer to model richer dependency patterns.

\begin{table*}[htbp]
\centering
\caption{Ablation Results for NC/AD Classification}
\label{tab:ablation_study}
\resizebox{\textwidth}{!}{
\begin{threeparttable}
\begin{tabular}{lccccccc}
\toprule
\textbf{Method} & \textbf{ACC (\%)} & \textbf{AUC (\%)} & \textbf{Recall (\%)} & \textbf{Precision (\%)} & \textbf{F1 (\%)} & \textbf{\shortstack{Node Ret.(\%)}} & \textbf{\shortstack{Edge Ret.(\%)}} \\
\midrule
w/o Prior & $83.70 \pm 4.37$ & $92.13 \pm 1.37$ & $86.42 \pm 9.89$ & $82.93 \pm 2.97$ & $84.38 \pm 5.02$ & 56.38 & 23.89 \\
w/o Stage 1 & $91.67 \pm 2.62$ & $97.62 \pm 0.77$ & $\mathbf{93.91 \pm 4.98}$ & $90.71 \pm 5.06$ & $92.11 \pm 2.44$ & 31.11 & 9.75 \\
w/o Stage 2 & $91.85 \pm 1.21$ & $\mathbf{97.99 \pm 0.56}$ & $93.55 \pm 3.47$ & $91.16 \pm 3.67$ & $92.23 \pm 1.01$ & 41.31 & 7.53 \\
w/o Proto. & $91.85 \pm 0.77$ & $97.85 \pm 0.40$ & $93.56 \pm 4.10$ & $91.06 \pm 2.37$ & $92.20 \pm 0.98$ & 45.69 & 10.03 \\
\textbf{PRISM (Ours)} & $\mathbf{92.78 \pm 1.37}$ & $97.62 \pm 0.65$ & $93.06 \pm 1.23$ & $\mathbf{92.67 \pm 3.04}$ & $\mathbf{93.55 \pm 2.39}$ & \textbf{26.88} & \textbf{4.74} \\
\bottomrule
\end{tabular}

\begin{tablenotes}[flushleft, para]
\footnotesize
\item Abbreviations: \textbf{Ret.}: Retention Ratio; \textbf{w/o Prior}: without Prior-Guided Structure Initialization; \textbf{w/o Stage 1}: without Dual-Path Disentanglement; \textbf{w/o Stage 2}: without Robustness Refinement; \textbf{w/o Proto.}: without Prototype Contrastive Loss. Data are presented as mean $\pm$ standard deviation.
\end{tablenotes}

\end{threeparttable}
}
\end{table*}

\subsubsection{Evaluation on NC vs.\ AD}
As shown in Table~\ref{tab:adni_comparison}, PRISM attains the best ACC (92.78\%), Recall (93.06\%), and F1-score (93.55\%) among all compared methods, with consistently low standard deviations across folds on ACC, AUC, and Recall, indicating both accurate and stable discrimination. Paired $t$-tests on the mean ACC of 10 independent repetitions (each involving a complete 5-fold cross-validation) further confirm that the accuracy gain of PRISM over each top-3 competitor is statistically significant after Bonferroni correction ($p < 0.01$). Fig.~\ref{fig:ncad_performance}(a) shows a clear separation between the predicted probability distributions of NC and AD, and the 5-fold ROC curves in Fig.~\ref{fig:ncad_performance}(b) yield an average AUC of 97.62\%.

\begin{figure}[pos=t]
    \centering
    \includegraphics[width=\columnwidth]{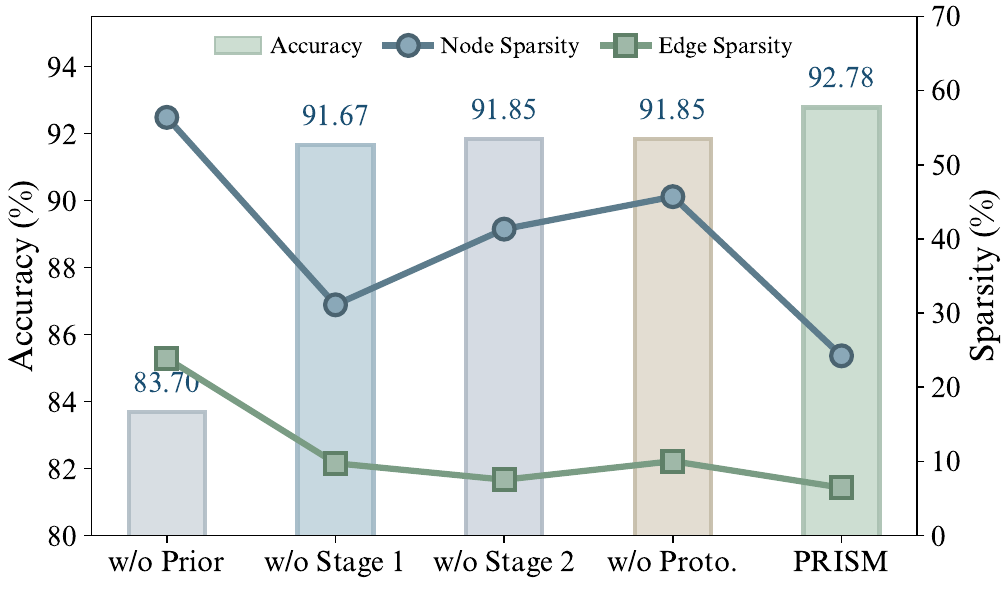} 
    \caption{Ablation study results. The bar chart shows accuracy, while the line plots indicate node and edge sparsity.}
    \label{fig:ablation_study}
\end{figure}

\subsubsection{Evaluation on MCI vs.\ AD}
MCI and AD represent adjacent stages along the disease continuum, and the structural differences between them are far subtler than those between NC and either disease group. Reliable discrimination between MCI and AD is nevertheless clinically important, as it directly informs disease progression monitoring and treatment planning. Table~\ref{tab:mci_ad_comparison} reports the performance on this task. PRISM attains the best ACC (80.28\%), Precision (83.38\%), F1-score (81.91\%), and Specificity (79.74\%), outperforming all 13 baselines. Against the top-3 competitors (GAT, GFNet, and 3D-ViT), the accuracy gain of PRISM is statistically significant after Bonferroni correction ($p < 0.01$ in all three comparisons), confirming that PRISM remains effective at capturing subtle discriminative patterns between adjacent disease stages.

\subsubsection{Evaluation on NC vs.\ MCI}
Since MCI represents a transitional stage between NC and AD with subtler cerebral alterations, NC vs.\ MCI is substantially more challenging than NC vs.\ AD. The general drop of all methods in Table~\ref{tab:target_dataset_comparison} confirms this. Even so, PRISM still leads on all metrics except specificity, reaching an ACC of 81.19\% and an AUC of 88.34\%. The improvements over the top-2 baselines GCN and GAT remain highly significant after Bonferroni correction ($p < 10^{-4}$), while the gain over PRGNN is close to but does not cross the corrected threshold ($p = 5.6\times10^{-2}$). The relatively high recall (76.24\%) indicates a lower tendency to miss MCI cases, which is desirable for screening-oriented settings.

\begin{table}[t]
\centering
\caption{Effect of Temperature $\tau$}
\label{tab:temperature_analysis}
\resizebox{\columnwidth}{!}{
    \begin{threeparttable}
        \begin{tabular}{lccccc}
        \toprule
        \textbf{$\boldsymbol{\tau}$} & \textbf{ACC (\%)} & \textbf{AUC (\%)} & \textbf{Recall (\%)} & \textbf{\shortstack{Node\\Ret.(\%)}} & \textbf{\shortstack{Edge\\Ret.(\%)}} \\
        \midrule
        \textbf{0.1} & 92.78 & 97.62 & 93.06 & 26.88 & 4.74 \\
        0.5 & 92.59 & 97.58 & 94.63 & \textbf{24.16} & 6.01 \\
        1.0 & 90.37 & 96.85 & 91.05 & 26.18 & 5.95 \\
        2.0 & \textbf{93.15} & 97.70 & \textbf{94.99} & 27.15 & 6.04 \\
        3.0 & 91.48 & \textbf{97.76} & 92.84 & 30.34 & \textbf{3.64} \\
        \bottomrule
        \end{tabular}
    \end{threeparttable}
}
\end{table}

\subsection{Ablation Studies}
To validate the necessity of each component in PRISM, we conducted a series of ablation studies as shown in Table~\ref{tab:ablation_study} and Fig.~\ref{fig:ablation_study}. The ablated components include: Prior-Guided Initialization, Stage 1 (Dual-Path Disentanglement), Stage 2 (Robustness Refinement), and Prototype Contrastive Loss. Our evaluation focuses on two critical metrics: classification performance and subgraph sparsity.

As shown in Table~\ref{tab:ablation_study}, removing the structural prior (w/o Prior) leads to severe degradation in both predictive performance and sparsity control. This confirms that without principled initialization, the model struggles to converge in the vast search space of dense graphs, resulting in sub-optimal solutions. Removing Stage 1 (w/o Stage 1) maintains reasonable accuracy (91.67\%) but significantly compromises structural compactness (Nodes: 31.11\% vs.\ 26.88\%, Edges: 9.75\% vs.\ 4.74\%), demonstrating that explicit separation of intrinsic and spurious paths is critical for establishing a sparse foundation. Similarly, removing Stage 2 (w/o Stage 2) simultaneously degrades sparsity (Nodes: 41.31\%) and reduces accuracy (91.85\%), highlighting the importance of cross-sample validation and refinement. Furthermore, ablating the prototype loss (w/o Proto.) causes the model to retain substantially more structures (Nodes: 45.69\% vs.\ 26.88\%, Edges: 10.03\% vs.\ 4.74\%) without notable accuracy improvement. This corroborates our earlier analysis: lacking explicit class-separability constraints, the invariance and sensitivity losses tend to greedily incorporate excessive nodes and edges into the intrinsic subgraph.

A closer look at Table~\ref{tab:ablation_study} reveals that several variants reach marginally higher Recall (93.91\% for w/o Stage 1) or AUC (97.99\% for w/o Stage 2), yet each of them does so at the cost of retaining 1.5 to 1.7 times more nodes and twice as many edges as the full PRISM. Accuracy, which jointly reflects both sensitivity and specificity, remains highest in the complete framework (92.78\%). The full PRISM therefore delivers the most favorable accuracy–sparsity trade-off across all configurations, identifying the sparsest subgraph (26.88\% nodes and 4.74\% edges) without sacrificing diagnostic discrimination. Additionally, removing the clinical feature nodes (age, sex, education, and APOE\,$\varepsilon$4) yields comparable performance (ACC: $92.04 \pm 2.82\%$, AUC: $97.96 \pm 0.56\%$), suggesting that the diagnostic signal is primarily driven by the sMRI-derived graph under the limited clinical variables used here.

\begin{table}[t]
\centering
\caption{Effect of Patch Size}
\label{tab:patch_size_analysis}
\resizebox{\columnwidth}{!}{
    \begin{threeparttable}
        \begin{tabular}{lccccc}
        \toprule
        \textbf{Size} & \textbf{Patches} & \textbf{ACC (\%)} & \textbf{AUC (\%)} & \textbf{Recall (\%)} & \textbf{F1 (\%)} \\
        \midrule
        20 & 441 & 89.81 & 96.04 & 89.96 & 90.11 \\
        \textbf{24} & \textbf{288} & \textbf{92.78} & \textbf{97.62} & \textbf{93.06} & \textbf{93.55} \\
        28 & 175 & 90.56 & 96.58 & 91.77 & 90.98 \\
        32 & 70 & 88.52 & 95.34 & 88.52 & 88.82 \\
        48 & 36 & 89.07 & 95.26 & 91.77 & 89.70 \\
        \bottomrule
        \end{tabular}
    \end{threeparttable}
}
\end{table}

\begin{figure*}[t]
    \centering
    \includegraphics[width=0.9\textwidth]{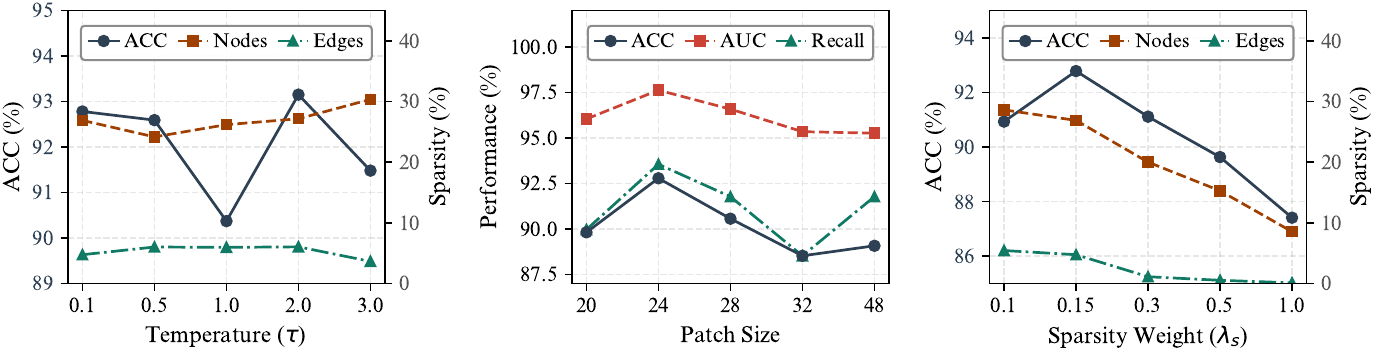}
    \caption{Parameter analysis for the Gumbel-Softmax temperature $\tau$ (left), the input patch size (middle), and the sparsity regularization weight $\lambda_s$ (right).}
    \label{fig:parameter_analysis}
\end{figure*}

\begin{table}[t]
\centering
\caption{Sensitivity Analysis of the Sparsity Regularization Weight $\lambda_s$.}
\label{tab:lambda_s}
\resizebox{\columnwidth}{!}{
    \begin{tabular}{cccccc}
    \toprule
    \textbf{$\boldsymbol{\lambda_s}$} & \textbf{ACC (\%)} & \textbf{AUC (\%)} & \textbf{Recall (\%)} & 
    \textbf{\shortstack{Node\\Ret. (\%)}} & 
    \textbf{\shortstack{Edge\\Ret. (\%)}} \\
    \midrule
    0.10 & 90.93 & 97.25 & \textbf{93.20} & 28.61 & 5.43 \\
    \textbf{0.15} & \textbf{92.78} & \textbf{97.62} & 93.06 & 26.88 & 4.74 \\
    0.30 & 91.11 & 96.82 & 92.49 & 20.00 & 1.11 \\
    0.50 & 89.63 & 96.86 & 90.70 & 15.28 & 0.52 \\
    1.00 & 87.41 & 96.30 & 89.62 & \textbf{8.54} & \textbf{0.11} \\
    \bottomrule
    \end{tabular}
}
\end{table}

\subsection{Parameter Analysis}
\subsubsection{Impact of Temperature}
The Gumbel-Softmax temperature $\tau$ controls the discreteness of the sampled masks: smaller values push the distribution toward a one-hot selection, while larger values produce softer boundaries. As shown in Table~\ref{tab:temperature_analysis} and Fig.~\ref{fig:parameter_analysis}, PRISM is largely insensitive to $\tau$ across the tested range of 0.1 to 3.0. ACC stays between 90.37\% and 93.15\%, AUC remains above 96.8\%, and no single setting dominates all metrics---$\tau = 2.0$ attains the highest ACC and Recall, $\tau = 3.0$ the highest AUC and the sparsest edges, while $\tau = 0.5$ gives the sparsest nodes. This stability indicates that the disentanglement quality of PRISM is driven by its progressive optimization scheme rather than by a finely tuned $\tau$.

\subsubsection{Impact of Patch Size}
We also evaluated the impact of patch size on model performance. As shown in Table~\ref{tab:patch_size_analysis} and Fig.~\ref{fig:parameter_analysis}, varying the patch size results in a significant fluctuation in the total number of patches. While smaller patch sizes offer finer granularity for modeling local regions, they may fail to capture complete local anatomical patterns due to limited receptive fields, leading to fragmented information. Conversely, larger patch sizes, despite reducing graph complexity, tend to average out critical, fine-grained pathological features due to lower resolution. Ultimately, the $24\times24\times24$ patch size achieved the best performance across all metrics, striking an optimal balance, and was thus selected as our final setting.

\subsubsection{Impact of Sparsity Regularization Weight}
\label{sec:lambda_s}

We further examined the effect of the sparsity regularization weight $\lambda_s$, which directly controls the compactness of the learned subgraph. As shown in Table~\ref{tab:lambda_s}, increasing $\lambda_s$ monotonically reduces node retention from 28.61\% to 8.54\% and edge retention from 5.43\% to 0.11\%, indicating that $\lambda_s$ provides direct and predictable control over subgraph sparsity. Classification performance remains relatively stable in the moderate range ($\lambda_s \in [0.1, 0.3]$), where ACC varies from 90.93\% to 92.78\% and AUC remains above 96.8\%. When $\lambda_s$ exceeds 0.5, accuracy begins to decline, suggesting that overly aggressive pruning removes diagnostically useful structures. The adopted setting, $\lambda_s = 0.15$, achieves the best overall trade-off, yielding the highest ACC (92.78\%) and AUC (97.62\%) while retaining only 26.88\% of nodes.

\begin{figure}[pos=t]
  \centering
  \includegraphics[width=\linewidth]{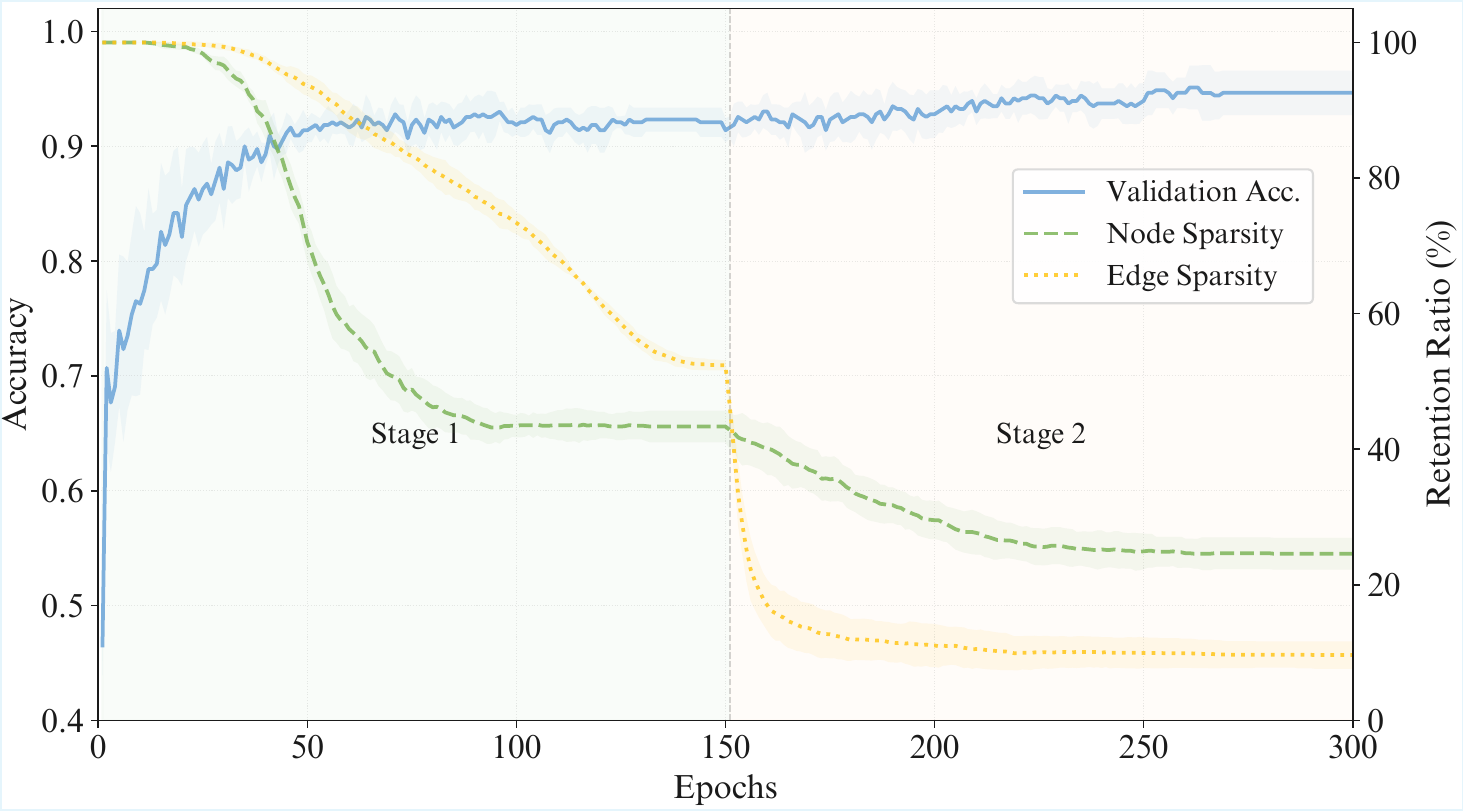}
    \caption{Training dynamics of PRISM across 5-fold cross-validation. Validation accuracy (left axis) rapidly improves and stabilizes, while graph complexity (right axis) dramatically decreases upon entering the disentanglement phase.}
  \label{fig:training_dynamics}
\end{figure}

\subsection{Computational Efficiency Analysis}
To assess the practical efficiency of PRISM, we present a comprehensive computational complexity analysis in Table~\ref{tab:complexity}, comparing our framework against state-of-the-art baselines. To ensure a fair comparison, all measurements were conducted on a single NVIDIA A30 GPU. 

As shown in Table~\ref{tab:complexity}, PRISM is computationally efficient, requiring only 1.17\,M parameters---substantially fewer than heavy Transformer-based architectures such as ADDFormer (141.85\,M) and 3D-ViT (88.20\,M). PRISM also achieves the lowest computational complexity at 4.38\,G FLOPs, matching the efficiency of the lightweight SGCN while maintaining stronger diagnostic performance. This 4.38\,G estimate already covers the full model pipeline: the lightweight 3D-DenseNet (0.06\,M parameters) accounts for most of the cost across all 288 patches, whereas the graph-stage operations add only 1.57\,M FLOPs. These results indicate that the graph disentanglement stage introduces only limited additional overhead. When extended to the full workflow, the end-to-end processing time is approximately 150.24\,s per subject, of which PRISM inference accounts for only 20.77\,ms; the remaining time is mainly consumed by standard sMRI preprocessing, including SPM12 registration and HD-BET skull stripping. Peak GPU memory during inference is only 121.33\,MB, which remains well within the capacity of entry-level GPUs. 

In terms of training overhead, the full three-stage pipeline completes in 30.8\,min on a single A30 GPU, of which the DenseNet backbone pretraining accounts for the majority (23.3\,min) as a standard one-time expense shared by all CNN-based methods, while the three PRISM-specific stages collectively require only 7.5\,min. These results suggest that PRISM is computationally feasible for computer-aided diagnostic workflows.

\begin{table}[t]
\centering
\caption{Computational Complexity Analysis}
\label{tab:complexity}  
\resizebox{\columnwidth}{!}{
    \begin{tabular}{lccc}
    \toprule
    \textbf{Method} & \textbf{Params (M)} & \textbf{FLOPs (G)} & \textbf{Time (ms)} \\
    \midrule
    GFNet & 15.77 & 19.14 & 7.00 \\
    I$^2$GNN & 11.95 & 163.62 & 23.59 \\
    DGLC & 16.73 & 13.33 & 25.18 \\
    ADDFormer & 141.85 & 30.49 & 23.92 \\
    M3T & 28.57 & 443.12 & 107.86 \\
    MMRN & \textbf{0.63} & 49.04 & 23.98 \\
    AAGN & 1.51 & 244.96 & 27.15 \\
    3D-ViT (MAE) & 88.20 & 45.22 & 18.92 \\
    SGCN & 0.14 & \textbf{4.38} & 22.32 \\
    nn-Mamba & 12.87 & 43.22 & \textbf{5.18} \\
    PRGNN & 5.05 & 5.09 & 21.99 \\
    \midrule
    \textbf{PRISM (Ours)} & 1.17 & \textbf{4.38} & 20.77 \\
    \bottomrule
    \end{tabular}
}
\end{table}

\begin{figure*}[htbp]
  \centering
  \includegraphics[width=\linewidth]{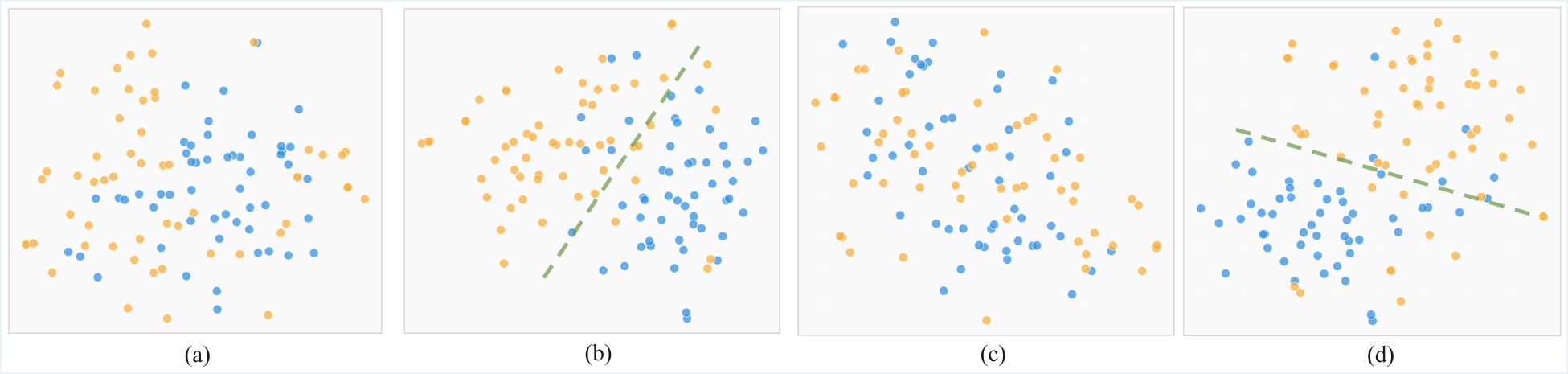}
  \caption{t-SNE visualization of graph feature embeddings from the test set at different disentanglement stages: (a) the original full graph, (b) the intrinsic subgraph identified in Stage 1, (c) the final disentangled spurious subgraph, and (d) the final intrinsic subgraph used for diagnosis. Blue and red points represent NC and AD subjects, respectively.}
  \label{fig:tsne_visualization}
\end{figure*}

\subsection{Visualization and Interpretability}
\subsubsection{Model Analysis}
To clearly illustrate the mechanism of graph disentanglement, we integrated t-SNE visualizations of feature distributions across different stages (Fig.~\ref{fig:tsne_visualization}) with the training dynamics of accuracy and sparsity (Fig.~\ref{fig:training_dynamics}). For the entangled full graph (Fig.~\ref{fig:tsne_visualization}(a)), substantial feature overlap exists between the AD and NC groups, blurring the decision boundary and underscoring the necessity of disentanglement. Following preliminary disentanglement, the Stage 1 subgraph (Fig.~\ref{fig:tsne_visualization}(b)) exhibits superior separability compared to the full graph; however, a joint analysis with the sparsity curves in Fig.~\ref{fig:training_dynamics} reveals that this intermediate subgraph still retains structural redundancy. Through subsequent refinement in the second stage, the final intrinsic subgraph (Fig.~\ref{fig:tsne_visualization}(d)) achieves an optimal balance between separability and conciseness. In contrast, the spurious subgraph (Fig.~\ref{fig:tsne_visualization}(c)) shows substantially weaker class separation, with features from the two groups more intermixed than in the intrinsic subgraph. To quantify this difference, we measured the linear CKA between the graph-level representations of the two branches ($0.55 \pm 0.14$) and trained a separate classifier on the frozen spurious subgraph, which reached only $66.48 \pm 3.86\%$ accuracy compared to $92.78 \pm 1.41\%$ for the intrinsic branch. These results indicate that the intrinsic subgraph captures the dominant diagnostic signal, while the spurious branch retains substantially weaker task-relevant information, consistent with the diffuse nature of AD-related gray matter atrophy where excluded regions may still show mild changes but contribute little to the classification boundary.

\begin{figure*}[!t]
    \centering
    \includegraphics[width=1\textwidth]{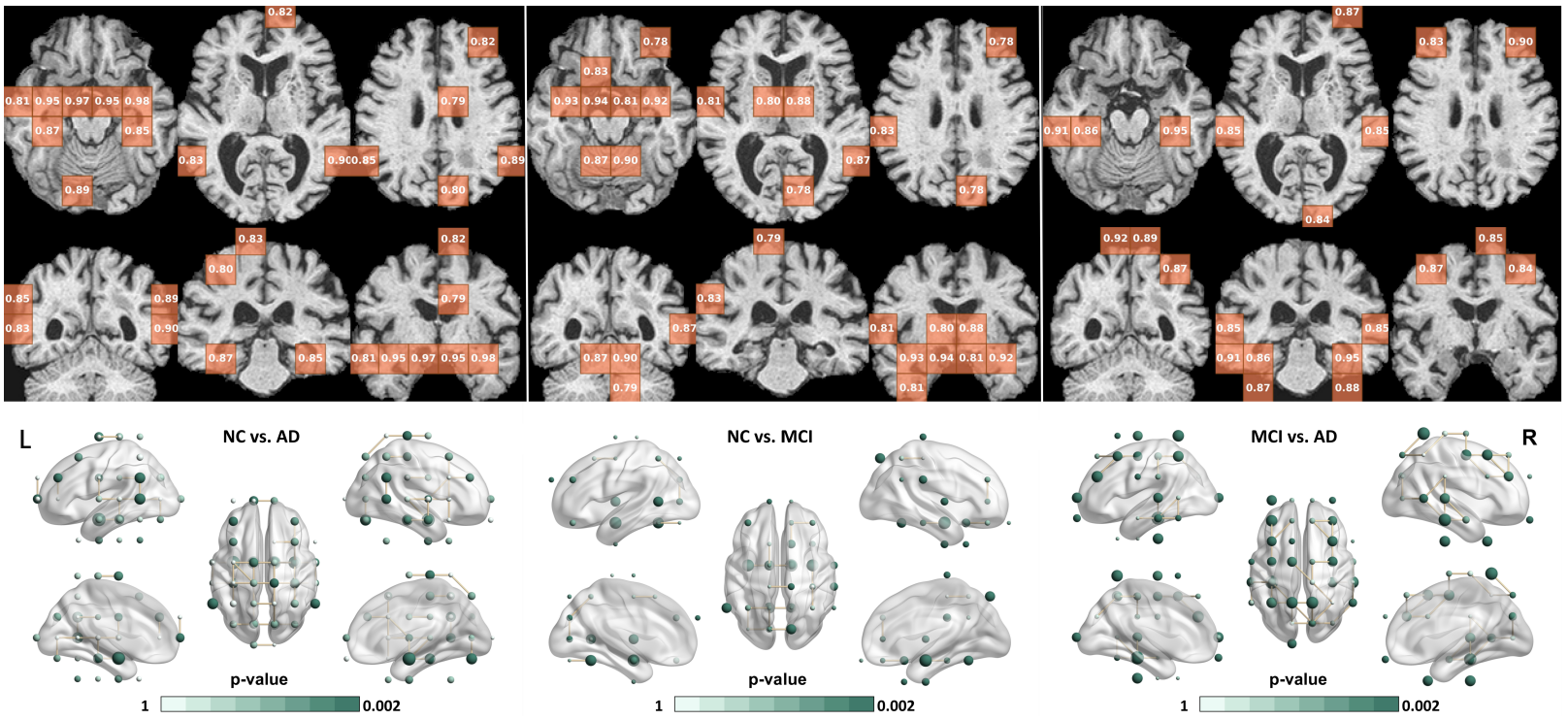}
    \caption{Task-specific visualization of PRISM-identified salient nodes and interconnections, with node size indicating importance score and node color indicating permutation-based statistical significance.}
    \label{fig:brain_visualization_combined}
\end{figure*}

\begin{table*}[!t]
\centering
\caption{Top-10 consensus biomarkers identified by PRISM across the three diagnostic tasks. Each patch is annotated with its two leading AAL regions (with volumetric ratios). Spearman correlations ($r_s$) are computed between patch-level grey matter volume and MMSE scores after adjusting for ICV, age, and sex.}
\label{tab:biomarker_union}
\setlength{\tabcolsep}{4pt}

\begin{minipage}{\textwidth}
\resizebox{\textwidth}{!}{%
\begin{tabular}{l ll ll ll}
\toprule
\multirow{2}{*}{\textbf{Rank}} 
& \multicolumn{2}{c}{\textbf{NC vs. AD}} 
& \multicolumn{2}{c}{\textbf{NC vs. MCI}} 
& \multicolumn{2}{c}{\textbf{MCI vs. AD}} \\
\cmidrule(lr){2-3} \cmidrule(lr){4-5} \cmidrule(lr){6-7}
& \textbf{Regions (Ratio)} & \textbf{$r_s$}
& \textbf{Regions (Ratio)} & \textbf{$r_s$}
& \textbf{Regions (Ratio)} & \textbf{$r_s$} \\
\midrule
1  & AMYG.R (0.72), HIP.R (0.36) & $+0.630^{**}$ 
   & AMYG.L (0.51), PHG.L (0.27) & $+0.339^{**}$ 
   & FFG.R (0.25), PHG.R (0.26)  & $+0.425^{**}$ \\

2  & AMYG.L (0.51), PHG.L (0.27) & $+0.642^{**}$ 
   & AMYG.L (0.49), HIP.L (0.25) & $+0.372^{**}$ 
   & PCUN.L (0.14), SPG.L (0.13) & $+0.347^{**}$ \\

3  & AMYG.L (0.49), HIP.L (0.25) & $+0.622^{**}$ 
   & AMYG.R (0.72), HIP.R (0.36) & $+0.368^{**}$ 
   & ITG.L (0.20), MTG.L (0.13)  & $+0.376^{**}$ \\

4  & AMYG.R (0.26), PHG.R (0.22) & $+0.643^{**}$ 
   & CRBL.4.5.R (0.50), CRBL.6.R (0.20) & $+0.110^{*}$ 
   & MFG.R (0.26), -- & $+0.182^{**}$ \\

5  & MTG.R (0.25), -- & $+0.540^{**}$ 
   & THA.R (0.48), PAL.R (0.63) & $+0.234^{**}$ 
   & SPG.R (0.16), -- & $+0.117^{*}$ \\

6  & ANG.R (0.27), SMG.R (0.11) & $+0.481^{**}$ 
   & SPG.L (0.17), PCUN.L (0.13) & $+0.077$ 
   & CRBL.10.R (0.68), CRBL.6.R (0.10) & $+0.154^{**}$ \\

7  & CRBL.6.L (0.25), CRBL.Crus1.L (0.17) & $+0.327^{**}$ 
   & MTG.R (0.25), -- & $+0.283^{**}$ 
   & IPL.R (0.38), SPG.R (0.28) & $+0.321^{**}$ \\

8  & FFG.L (0.21), HIP.L (0.21) & $+0.642^{**}$ 
   & CRBL.4.5.L (0.47), CRBL.6.L (0.26) & $+0.081$ 
   & PreCG.L (0.32), -- & $+0.212^{**}$ \\

9  & FFG.R (0.25), PHG.R (0.26) & $+0.656^{**}$ 
   & OLF.L (0.76), REC.L (0.35) & $+0.226^{**}$ 
   & CRBL.7b.L (0.14), CRBL.8.L (0.11) & $+0.110^{*}$ \\

10 & SMG.L (0.21), ANG.L (0.22) & $+0.455^{**}$ 
   & SMG.L (0.62), -- & $+0.200^{**}$ 
   & ORBmid.R (0.10), -- & $+0.190^{**}$ \\

\bottomrule
\end{tabular}%
}

\par
\footnotesize
\noindent\parbox{\textwidth}{\raggedright
$^{*}p < 0.05$; $^{**}p < 0.01$. Node importance scores survived Benjamini--Hochberg FDR correction ($p_{\mathrm{FDR}} < 0.05$) in 500 label permutations.}

\end{minipage}
\end{table*}

\subsubsection{Identification of Diagnostically Relevant Candidate Biomarkers}
To examine the clinical relevance of the brain regions identified by PRISM, we defined the learned node and edge mask weights as importance scores and averaged them across 10 repetitions of 5-fold cross-validation to obtain consensus biomarkers for each task. The identified nodes and edges were visualized using BrainNet Viewer, as shown in Fig.~\ref{fig:brain_visualization_combined}. To verify that these selections were not driven by chance, we carried out a label permutation test with 500 permutations, each involving a complete 5-fold cross-validation under shuffled labels. Across all three tasks, the top-10 nodes reached the minimum attainable uncorrected $p$-value ($1/501 \approx 0.002$) and survived Benjamini--Hochberg FDR correction ($p_{\text{FDR}} < 0.05$). We further examined their clinical relevance by computing Spearman rank correlations between patch-level grey matter volume and MMSE scores, after adjusting for intracranial volume, age, and sex. The results are summarized in Table~\ref{tab:biomarker_union}.

Most of the identified biomarkers overlap with regions reported in existing clinical studies. Across all three tasks, the top-ranked nodes are concentrated in the medial temporal lobe, particularly the hippocampus, amygdala, and parahippocampal gyrus. The bilateral amygdala dominates the NC vs.\ AD ranking and remains highly ranked in the earlier NC vs.\ MCI task. Previous studies have shown that amygdala atrophy is already comparable to hippocampal atrophy in very mild AD and is a strong predictor of global cognitive severity~\citep{poulin2011amygdala}. Similarly, parahippocampal volume has been reported to discriminate among healthy controls, amnestic MCI, and mild AD more sensitively than the hippocampus itself~\citep{echavarri2011atrophy}. Our model also identified the left olfactory cortex in the NC vs.\ MCI task, which is consistent with evidence that olfactory-related regions undergo early structural changes in prodromal AD~\citep{murphy2019olfactory}. Beyond the medial temporal lobe, the discriminative pattern expands as the disease progresses. The NC vs.\ AD task involves lateral temporal, temporoparietal, and cerebellar regions, while the MCI vs.\ AD task further highlights the fusiform gyrus, precuneus, and middle frontal gyrus. This spatial distribution is consistent with the Braak staging framework, in which neurofibrillary pathology spreads from transentorhinal and hippocampal regions to the inferior temporal neocortex and then to association cortices~\citep{braak2006staging}. It also agrees with longitudinal VBM evidence showing that fusiform and inferior temporal atrophy can appear years before MCI-to-AD conversion, whereas parietal and frontal involvement tends to emerge closer to dementia onset~\citep{whitwell2008mri}.

The identified regions also show a clear cognitive gradient. In NC vs.\ AD, all ten top-ranked regions correlate positively with MMSE at $p<0.01$, and the mean $|r_s|$ reaches 0.564, about twice the whole-brain average of 0.291. This indicates that preserved grey matter in these regions is closely related to better cognitive function. The correlation attenuates in the within-disease contrasts, as expected: the MCI vs.\ AD and NC vs.\ MCI tasks yield mean $|r_s|$ of 0.243 and 0.229, close to their whole-brain baselines of 0.186 and 0.144, reflecting the narrower cognitive range within and adjacent to the disease population.

\subsubsection{Analysis of Sex-Dimorphic Patterns}
To investigate sex-specific topological heterogeneity in AD pathology, we performed sex-stratified experiments on the NC vs.\ AD task, training and evaluating the complete PRISM framework separately on the male and female subsets. For each sex, we conducted 10 independent repetitions of 5-fold cross-validation. We then quantified the overlap between the male and female salient regions using the Dice coefficient based on the Top-15 nodes, and assessed its significance with 10,000 label permutations. The observed overlap was significantly lower than the permutation baseline, with an observed Dice coefficient of 0.53 compared with $0.84 \pm 0.07$ under permutation ($p < 0.001$). This indicates that the spatial divergence between the two saliency patterns is statistically meaningful rather than attributable to chance. We further computed 95\% confidence intervals for node importance scores across all 288 nodes and performed Mann--Whitney U tests with Benjamini--Hochberg FDR correction. Table~\ref{tab:sex_diff_regions} reports the ten FDR-significant regions with the largest effect sizes. All of them satisfied $p_{\mathrm{FDR}} < 0.0001$, and their confidence intervals were clearly separated between sexes, further supporting the stability of these sex-related differences.

\begin{figure}[pos=t] 
    \centering
    \includegraphics[width=\columnwidth]{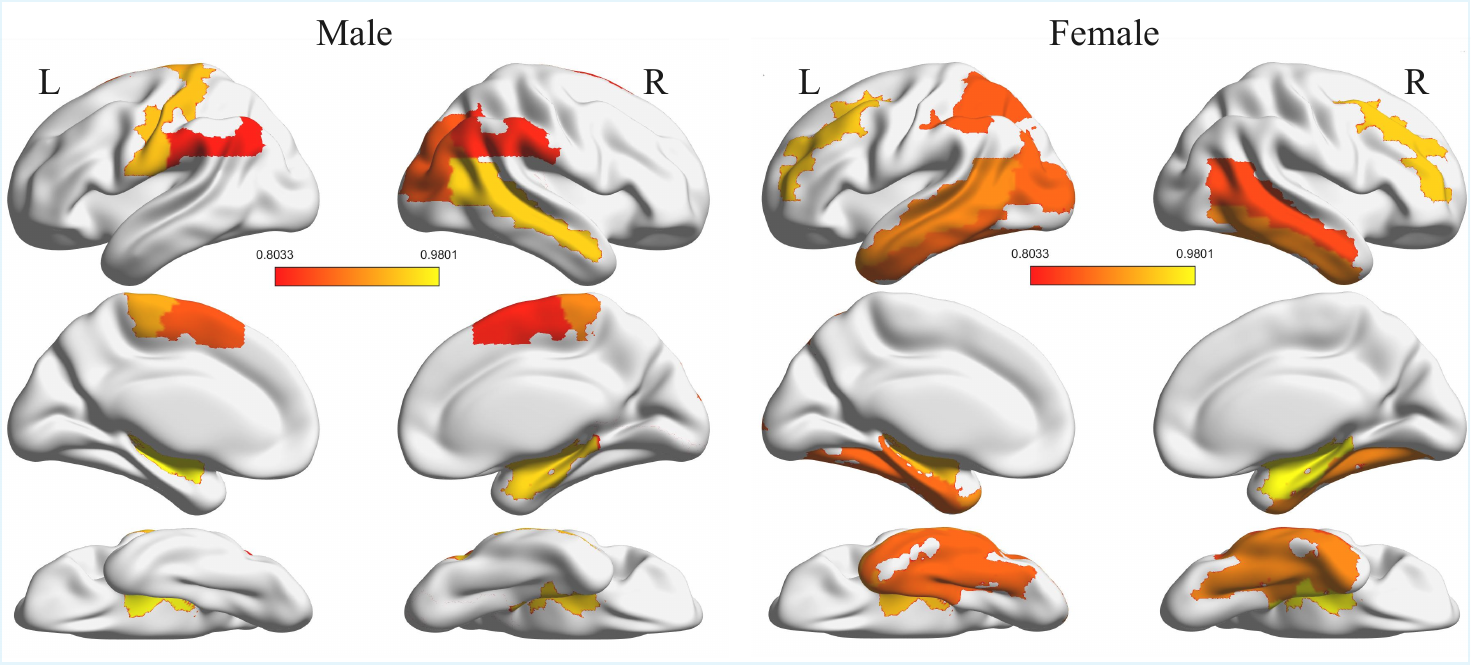}
    \caption{Sex-specific visualization of the top 15 salient ROIs for AD diagnosis.}
    \label{fig:sex_patterns}
\end{figure}

Based on these quantitative results, the sex-specific topological patterns shown in Fig.~\ref{fig:sex_patterns} admit a coherent neurobiological interpretation. Female patients showed stronger saliency in temporal regions, with particularly prominent involvement of the middle temporal gyrus, whereas the temporal pattern in males appeared relatively more concentrated. Females also exhibited stronger involvement in medial and superior prefrontal regions, whereas males showed greater discriminability in sensorimotor-related areas, most notably the postcentral gyrus \cite{li2021sex,malpetti2017gender}. Overall, these findings suggest that the topological patterns underlying AD discrimination differ between sexes, with females showing more pronounced temporal-prefrontal involvement and males showing relatively stronger sensorimotor contributions.

\begin{table}[t]
\centering
\caption{Top 10 regions showing significant sex-related differences in node importance for NC vs. AD classification.}
\label{tab:sex_diff_regions}
\setlength{\tabcolsep}{3.2pt}
\resizebox{\columnwidth}{!}{
    \begin{threeparttable}
        \begin{tabular}{l c c c}
        \toprule
        \textbf{Regions} & \textbf{Male Mean (95\% CI)} & \textbf{Female Mean (95\% CI)} & \textbf{\(|d|\)} \\
        \midrule
        PoCG.L, IPL.L          & 0.892 [0.869, 0.915] & 0.642 [0.596, 0.687] & 1.96$^{***}$ \\
        MTG.L                  & 0.727 [0.688, 0.766] & 0.908 [0.885, 0.931] & 1.60$^{***}$ \\
        MOG.L, IOG.L           & 0.460 [0.412, 0.508] & 0.685 [0.649, 0.721] & 1.50$^{***}$ \\
        CRBL.6.L, VERM.7       & 0.842 [0.805, 0.880] & 0.628 [0.583, 0.673] & 1.47$^{***}$ \\
        SFGmed.R, SFGdor.R     & 0.554 [0.518, 0.589] & 0.731 [0.696, 0.765] & 1.44$^{***}$ \\
        SFGmed.L, SFGdor.L     & 0.549 [0.511, 0.586] & 0.730 [0.692, 0.767] & 1.38$^{***}$ \\
        ROL.L, SMG.L           & 0.528 [0.490, 0.566] & 0.723 [0.676, 0.770] & 1.30$^{***}$ \\
        MOG.R, SOG.R           & 0.822 [0.785, 0.859] & 0.655 [0.618, 0.692] & 1.29$^{***}$ \\
        THA.L, HIP.L           & 0.582 [0.536, 0.627] & 0.758 [0.724, 0.792] & 1.24$^{***}$ \\
        MFG.R, SFGdor.R        & 0.664 [0.624, 0.703] & 0.811 [0.777, 0.844] & 1.14$^{***}$ \\
        \bottomrule
        \end{tabular}
        \begin{tablenotes}[flushleft]
            \footnotesize
            \item Values are reported as mean with 95\% confidence intervals. $^{***}p < 0.001$ (FDR-corrected).
        \end{tablenotes}
    \end{threeparttable}
}
\end{table}

\subsubsection{Misclassification Analysis}
To better understand when PRISM is likely to fail, we analyzed misclassified subjects across the three diagnostic tasks using MMSE, age, and sex, with group differences assessed by two-sample t-tests and chi-square tests (Table~\ref{tab:misclassification}). Across all tasks, false negatives had significantly higher MMSE scores than correctly classified patients (24.64 vs. 22.24 in NC/AD, 26.53 vs. 24.29 in NC/MCI, and 23.44 vs. 22.17 in MCI/AD; all $p < 0.001$), suggesting that PRISM is less sensitive to early-stage patients with relatively mild atrophy. In NC/AD, the miss rate also decreased monotonically from 22.2\% for MMSE $\geq 26$ to 8.8\% for MMSE 21--25 and 0.0\% for MMSE $< 21$. In NC/AD, the miss rate also decreased monotonically from 22.2\% for MMSE $\ge$ 26 to 8.8\% for MMSE 21--25 and 0.0\% for MMSE $<$ 21. Early-stage patients often show spatially diffuse and low-magnitude AD-related structural changes, making it difficult to identify a compact and stable diagnostic subgraph from sMRI alone. The sparsity objective in PRISM further concentrates the learned subgraph on regions with clear atrophy signals, which may inadvertently reduce sensitivity to subtle early-stage changes distributed across a broader set of regions. In contrast, false positives were significantly older than correctly classified subjects (78.64 vs. 75.53, 80.88 vs. 76.69, and 77.39 vs. 74.23 years; all $p < 0.01$), consistent with the known overlap between age-related atrophy and early neurodegeneration on sMRI. Sex was not significantly associated with either error type in any task. Overall, PRISM is most reliable in patients with clearer structural abnormalities, while caution is needed for cognitively preserved early-stage cases and older healthy subjects whose atrophy patterns may resemble neurodegeneration.

\begin{table}[t]
\centering
\caption{Comparison of correctly classified and misclassified subjects across diagnostic tasks.}
\label{tab:misclassification}
\resizebox{\columnwidth}{!}{%
\begin{threeparttable}
\begin{tabular}{l l c c c c}
\toprule
\multirow{2}{*}{\textbf{Task}} & \multirow{2}{*}{\makecell{\textbf{Error} \\ \textbf{(Real $\rightarrow$ Pred)}}} & \multicolumn{4}{c}{\textbf{Correct / Missed Prediction}} \\
\cmidrule(lr){3-6}
 & & \textbf{n} & \textbf{MMSE} & \textbf{Age (years)} & \textbf{Sex (\% Male)} \\
\midrule
\multirow{2}{*}{NC / AD} & AD $\rightarrow$ NC & 254 / 25 & 22.24 / 24.64$^{**}$ & 75.88 / 73.52 & 50.4 / 48.0 \\
                            & NC $\rightarrow$ AD & 231 / 30 & 29.13 / 29.07 & 75.53 / 78.64$^{**}$ & 47.1 / 50.0 \\
\multirow{2}{*}{NC / MCI} & MCI $\rightarrow$ NC & 103 / 36 & 24.29 / 26.53$^{**}$ & 77.18 / 76.36 & 63.1 / 47.2 \\
                             & NC $\rightarrow$ MCI & 152 / 33 & 29.20 / 29.18 & 76.69 / 80.88$^{**}$ & 29.6 / 36.4 \\
\multirow{2}{*}{MCI / AD} & AD $\rightarrow$ MCI & 218 / 61 & 22.17 / 23.44$^{**}$ & 75.64 / 75.75 & 52.3 / 44.3 \\
                             & MCI $\rightarrow$ AD & 176 / 50 & 27.09 / 26.54 & 74.23 / 77.39$^{*}$ & 58.5 / 64.0 \\
\bottomrule
\end{tabular}
\begin{tablenotes}[flushleft]
\footnotesize
\item For each error type, values are reported as the mean of the correctly classified group versus the misclassified group. $^{*}p < 0.05$, $^{**}p < 0.01$.
\end{tablenotes}
\end{threeparttable}
}
\end{table}

\section{Limitations and Future Work}
Despite the encouraging results, several limitations should be noted. First, our interpretability analysis is mainly focused on the node level, while edge-level interpretation remains relatively limited. This is because the edges in our framework are derived from sMRI-based morphological similarity, whose clinical meaning is inherently less direct than functional or structural connectivity. As a result, the identified edges are difficult to relate to the connectomics literature, which is largely built on fMRI or DTI. A natural next step is to extend PRISM toward multi-modal graph construction by retaining sMRI features as node attributes, using DTI tractography to define structural edges, and incorporating resting-state fMRI connectivity as an additional edge view. Under such a setting, the dual-path framework could disentangle intrinsic and spurious information jointly across morphological, structural, and functional relationships. Co-registered cohorts such as ADNI-3 and HCP-Aging could provide a practical basis for this extension.

It is also important to note that the intrinsic subgraph identified by PRISM is defined in a task-driven sense. It captures the regions that are most discriminative for the classification objective, which may overlap substantially, but not perfectly, with regions of primary pathological involvement. The identified regions should therefore be interpreted as a diagnostically relevant biomarker set rather than as a definitive map of pathology. At the same time, the current study is limited to cross-sectional AD diagnosis and does not yet address generalization to non-AD dementias, such as vascular dementia or dementia with Lewy bodies, nor does it model longitudinal disease progression. In addition, the ADNI and OASIS cohorts are demographically skewed toward highly educated participants of predominantly European ancestry, so validation on more diverse and representative populations remains necessary. Taken together, these considerations suggest that PRISM is better viewed as a computer-aided diagnostic tool that supports clinical judgment rather than replacing it. Cross-cohort generalization remains limited, and further validation on independent cohorts is needed before any broader clinical use can be considered.

\section{Conclusion}
In this paper, we proposed PRISM, a progressive subgraph disentanglement framework for sMRI-based Alzheimer's disease diagnosis and biomarker discovery. Within a unified, multi-stage `Probe-Disentangle-Refine' process, our framework simultaneously addresses the dual challenges of intrinsic pattern recognition and spurious structure suppression, aiming to learn sparse yet robust intrinsic subgraphs from complex and noisy brain networks. Extensive experiments on the ADNI and OASIS datasets demonstrated the effectiveness of PRISM. Our method not only surpassed various state-of-the-art approaches in classification accuracy but also identified core brain regions that are consistent with known AD-related atrophy patterns. This offers a viable approach to interpretable diagnosis of brain diseases. Finally, we acknowledge the limitation of our current work regarding connectomic interpretability and plan to incorporate explicit connectivity data (e.g., from fMRI or DTI) in future research to construct more biologically comprehensive brain networks, thereby improving biological interpretability.

\printcredits

\section*{Acknowledgements}
This work was supported by the National Natural Science Foundation of China under Grant 62401481 and Grant T2541052, Natural Science Foundation of Sichuan Province under Grant 2025ZNSFSC1450, China Postdoctoral Science Foundation under Grant 2024M752683.

\bibliographystyle{elsarticle-num}

\bibliography{cas-refs}

\end{document}